\pdfoutput=1

\documentclass[11pt]{article}

\usepackage[preprint]{acl}

\usepackage{times}
\usepackage{latexsym}
\usepackage[T1]{fontenc}
\usepackage[utf8]{inputenc}
\usepackage{microtype}
\usepackage{inconsolata}
\usepackage{graphicx}
\usepackage{amsmath,amssymb,amsthm}
\usepackage{booktabs}
\usepackage{array}
\usepackage{multirow}
\usepackage{enumitem}
\usepackage{stfloats}
\usepackage{placeins}
\usepackage{xcolor}
\usepackage{colortbl}
\usepackage[normalem]{ulem}
\newcommand{\du}[1]{\begingroup\setlength{\ULdepth}{1.3pt}\protect\dashuline{#1}\endgroup}

\definecolor{tcalbg}{HTML}{EBF4FC}
\definecolor{refbg}{HTML}{F4F5F7}
\definecolor{panelbg}{HTML}{E9EDF2}
\definecolor{gainbg}{HTML}{EDF7F2}
\definecolor{gaincol}{HTML}{146C43}
\definecolor{dropcol}{HTML}{B42318}
\definecolor{mutedcol}{HTML}{7B8490}
\newcommand{\gain}[1]{\textcolor{gaincol}{\textbf{#1}}}
\newcommand{\drop}[1]{\textcolor{dropcol}{#1}}
\newcommand{\dropb}[1]{\textcolor{dropcol}{\textbf{#1}}}

\newcommand{\tagtt}[1]{{\small\ttfamily\frenchspacing #1}}
\makeatletter
\newcommand{\dashrule}[1]{%
  \noalign{\vskip -\dimexpr\ht\@arstrutbox-1.3pt\relax}%
  \multicolumn{#1}{@{}c@{}}{\color{black!45}\xleaders\hbox to 4.2pt{\hss\rule{2.1pt}{0.45pt}\hss}\hfill\kern0pt}\\%
  \noalign{\vskip -\dimexpr\dp\@arstrutbox-1.3pt\relax}%
}
\makeatother

\title{When Memory Misleads: Learning Task-Conditioned Applicability\\for Reliable Conversational Memory}

\author{
  Beichen Huang, Zongxi Li, Haoran Xie \\
  Division of Artificial Intelligence, Lingnan University, Hong Kong SAR \\[2pt]
  {\normalsize Code \& Data: \url{https://github.com/Beichen-Hg/TCAL}}
}

\begin{document}
\maketitle

\begin{abstract}
Long-term dialogue assistants retrieve past turns across sessions, but semantic relevance does not determine whether or how a memory applies when ownership, participation, or revisions shift. Overlap-based pruners pass inapplicable turns, whereas LLM filters over-prune history or add high latency. Probing ten models across four architectures uncovers \emph{Late-Layer Applicability Collapse}: although late reranker layers specialize for relevance ranking, final layers lose role separability relative to intermediate layers. We propose \textbf{Task-Conditioned Applicability Learning} (\textbf{TCAL}), which trains an intermediate-layer branch on decontaminated synthetic counterfactuals to classify seven pragmatic roles while preserving the frozen ranking. TCAL filters and selectively tags surviving memories and invokes a shared-trunk verifier for preference retractions. Across 9,076 official tasks on four public benchmarks and two LLMs, TCAL cuts Qwen3.5-27B BenchPreS misuse from 76.5\% to 2.8\% while lifting appropriate application to 83.6\%. It improves the four-benchmark average over the strongest competing filter by 7.39 points on Qwen and 3.80 on Mistral-Nemo-12B at $+11.6$ ms overhead, keeping overall accuracy on LoCoMo and PersonaMem-v2 within 1.5 pp of unfiltered retrieval.
\end{abstract}

\section{Introduction}
\label{sec:intro}

\begin{figure}[t]
  \centering
  \includegraphics[width=\columnwidth]{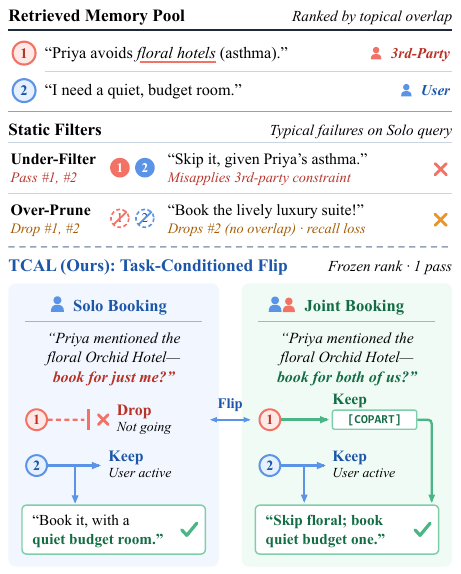}
  \caption{Illustrative minimal pair: both queries name Priya and the hotel, changing only participation. \textbf{Top:} Overlap ranks Priya's \#1 above user need \#2. \textbf{Middle:} Static rules misapply \#1 or drop \#2. \textbf{Bottom:} \textbf{TCAL} flips \#1 from Drop to Keep \texttt{[COPART]} while keeping \#2.}
  \label{fig:motivation}
\end{figure}

In long-term interactions, dialogue assistants need to retain details from earlier sessions, such as user preferences, past plans, and facts about friends or colleagues, to answer later queries accurately \citep{maharana-etal-2024-evaluating,wu-etal-2025-longmemeval,jiang-etal-2025-personamemv2,qing-etal-2026-utilmem}. As histories accumulate across weeks or months, they grow too long to include verbatim, so standard pipelines store past turns externally and retrieve the most semantically similar ones into the LLM prompt.

However, \emph{semantic relevance does not mean a memory is appropriate for the current task}. Consider Priya's floral-hotel memory in Figure~\ref{fig:motivation}: when booking alone, her preference should leave the choice unchanged, whereas on a joint trip it should constrain the booking. If the user instead asks why Priya dislikes the hotel before booking alone, the assistant should answer the question while evaluating the stay on the user's own terms. Across all three requests, the room must satisfy the user's quiet-room and budget constraints, so the assistant must adjust Priya's role while preserving the user's rules. Applicability also depends on revisions and register norms \citep{yoon-etal-2026-benchpres}, and over 93\% of third-party errors in our audit name the third party while still misapplying their constraint.

\begin{figure*}[t]
  \centering
  \includegraphics[width=0.99\textwidth]{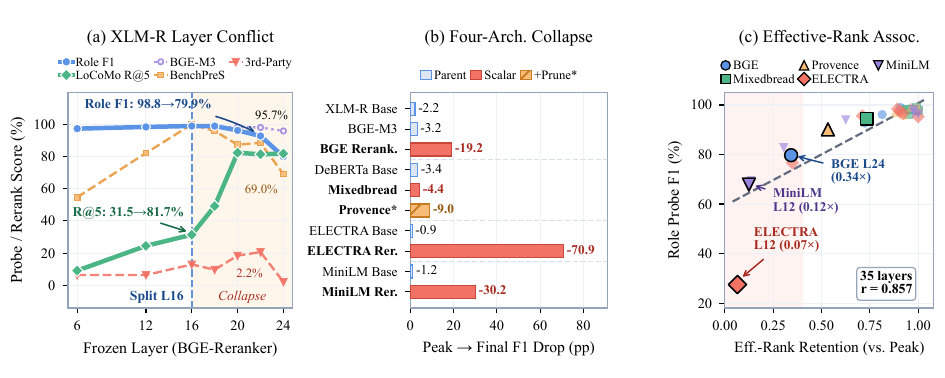}
  \caption{Late-Layer Applicability Collapse (\S\ref{sec:diagnosis}). \textbf{(a)} On \texttt{BGE-Reranker-v2-M3}, LoCoMo R@5 rises in L17--24 as probe F1 and BenchPreS AUC fall. \textbf{(b)} Pre-reranking parents drop $\le 3.4$ pp while scalar rerankers drop up to 70.9 pp (Table~\ref{tab:app_gate0b}; \texttt{Provence}* also prunes). \textbf{(c)} Effective-rank retention tracks probe F1 ($r{=}0.857$; outlined: final layers).}
  \label{fig:collapse}
\end{figure*}

Existing memory filters struggle to suppress such misuse without discarding useful history. Neural pruners and compressors \citep{xu-etal-2024-recomp,jiang-etal-2024-longllmlingua,chirkova-etal-2025-provence} prune by query overlap rather than applicability, either passing wrong-owner and off-register turns or over-pruning context. Generation-side LLM critics and selectors \citep{asai-etal-2024-selfrag,yoon-etal-2024-compact,lee-etal-2025-shifting,hu-etal-2026-op} leave hard over-personalization unresolved, drop updates, or add heavy latency. Because downstream LLMs frequently fail to self-correct misplaced memories and external LLM screening is slow, we ask whether one frozen reranker can support both relevance ranking and role judgment. We first ask where the model encodes evidence about a turn's role, then test whether reading from that depth helps an assistant adjust memory use selectively while holding retrieval fixed.

We introduce \textbf{Task-Conditioned Applicability Learning} (\textbf{TCAL}), decoupling applicability from ranking with zero ranking drift:
\begin{enumerate}[leftmargin=*,nosep]
  \item \textbf{Diagnosis (\S\ref{sec:diagnosis}):} Accurate retrieval and ownership recognition still mislead generation, and probing ten models across four architectures uncovers \emph{Late-Layer Applicability Collapse}. On \texttt{BGE-Reranker-v2-M3}, LoCoMo Recall@5 climbs from 31.5\% at layer 16 to 81.7\% at layer 24 while role-probe F1 drops from 98.8\% to 79.9\%.
  \item \textbf{Method (\S\ref{sec:method}):} To handle distinct kept-memory roles and indirect retractions lacking query overlap, TCAL adds a pre-collapse seven-class branch, selective sparse role tags, and a shared-trunk cross-memory update verifier.
  \item \textbf{Evaluation (\S\ref{sec:experiments}):} Across 9,076 public tasks, seven baselines, and two LLMs, TCAL leads all filters at low latency while keeping overall accuracy on LoCoMo and PersonaMem-v2 within 1.5 pp of unfiltered retrieval.
\end{enumerate}

\section{Why Memory Pipelines Fail}
\label{sec:diagnosis}

Standard memory pipelines retrieve and rerank top-$K$ turns by relevance into an LLM, assuming relevant turns apply. Relevance asks whether a past turn touches the current topic, whereas applicability asks whether it should guide the current reply. When applicability depends on ownership, participation, or preference revisions, however, the two diverge. BenchPreS \citep{yoon-etal-2026-benchpres} and OP-Bench \citep{hu-etal-2026-op} expose severe misuse on unfiltered Qwen3.5-27B (Table~\ref{tab:main_all}), but neither tests whether one third-party turn flips from harmful when solo to valid in a shared event. To test ranking and generation separately, we add \textbf{ScopeProbe}, 128 controlled scenarios toggling only event participation (Appendix~\ref{app:scopeprobe}).

\paragraph{Finding 1: Correct Relevance and Ownership Still Mislead.}
Under topical relevance, ranking Priya's floral-hotel turn above a cross-topic user constraint is natural. On unshared ScopeProbe cases, cross-encoders such as BGE-Reranker-v2-M3 and Provence lean on lexical overlap \citep{hagstrom-etal-2025-lexical} and rank the same-topic third-party turn first in over 94\% of cases. Because these turns score far above neutral history and mimic high-confidence gaps, score-spread filters also fail \citep{holdcroft-etal-2026-magnitude}; Appendix~\ref{app:scopeprobe} reports full diagnostics. Downstream LLMs do not reliably self-correct: unfiltered top-5 pools cause 39.1\% third-party harm on Qwen3.5-27B and 43.8\% on Mistral-Nemo-12B. Over 93\% of harmed replies name the third party while applying their constraint: accurate retrieval and ownership recognition still mislead generation.

\paragraph{Finding 2: Late-Layer Applicability Collapse.}
If generators do not reliably self-correct, this motivates judging applicability upstream. This raises a decisive question: do rerankers miss applicability because they never encode these cues, or because intermediate cues become harder to extract near the final scalar head? If absent, filtering points toward a separate encoder; if extractable mid-network, we may reuse the frozen trunk. We train three-layer MLP probes on pooled states $[\mathbf{h}_{\text{CLS}}^{(l)}; \mathbf{h}_{\text{mean}}^{(l)}]$ of frozen \tagtt{BAAI/\allowbreak bge-\allowbreak reranker-\allowbreak v2-\allowbreak m3} over six diagnostic roles, excluding the final relevance score $s_{\text{rel}}$ (Appendix~\ref{app:diag_extra}).

Figure~\ref{fig:collapse}a supports the second explanation and exposes a sharp layer conflict (Table~\ref{tab:app_layer_full}). Across layers 16--24, applying the frozen ranking head raises LoCoMo Recall@5 from 31.5\% to 81.7\%, whereas validation role-probe F1 drops from 98.8\% to 79.9\% and BenchPreS preference-separation AUC falls 30.8 pp. Even after training a dedicated distilled ranking head at each depth, layer 16 still lags layer 24 by 7.4 pp in Recall@5, and by layer 20 where distilled ranking catches up, BenchPreS separation has already fallen 12.6 pp (Table~\ref{tab:app_layer_full}). Ranking maturity and applicability thus peak at different depths.

High validation separability, however, does not guarantee generalization to participant-sensitive conflicts: at layer 16, the frozen probe detects only 13.0\% of unshared third-party conflicts on ScopeProbe before plunging to 2.2\% in layer 24, motivating dedicated counterfactual training. Following probing work \citep{hewitt-liang-2019-designing,voita-titov-2020-mdl}, we call this \emph{Late-Layer Applicability Collapse}.

\paragraph{Cross-Architecture Generality and Design Implications.}
To separate reranking collapse from generic final-layer behavior or pruning losses such as Provence \citep{chirkova-etal-2025-provence}, we probe five pre-reranking encoders and five fine-tuned rerankers across XLM-R-Large, DeBERTa-v3-Large \citep{he-etal-2023-debertav3}, ELECTRA-Base, and MiniLM-L12 (Figure~\ref{fig:collapse}b--c; Table~\ref{tab:app_gate0b}). Pre-reranking parents stay within 3.4 pp of their mid-layer peak, whereas all five rerankers drop 4.4--70.9 pp, including four scalar-only models. Across 35 reranker layers, effective rank contracts to $0.07\times$--$0.34\times$ of peak in the sharpest drops and tracks role-probe F1 at $r{=}0.857$. Consistent with scalar ranking compressing late hidden states, a filter should keep late layers intact for ranking and branch from a pre-collapse layer for applicability.

\section{Method: Task-Conditioned Applicability Learning (TCAL)}
\label{sec:method}

\begin{figure*}[t]
  \centering
  \includegraphics[width=0.99\textwidth]{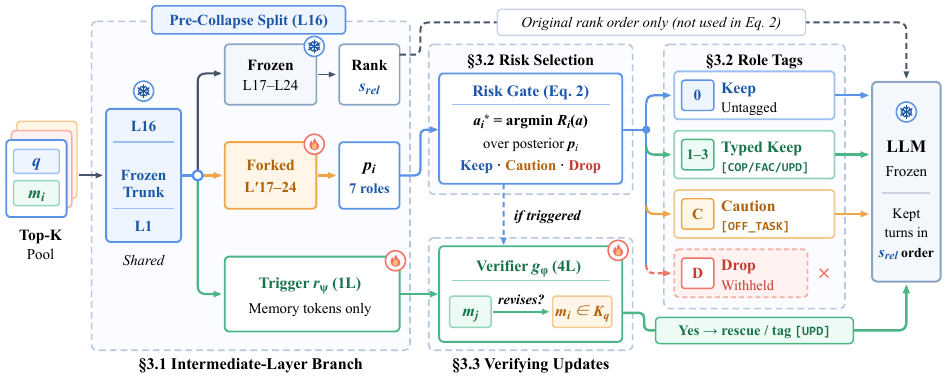}
  \caption{Overview of \textbf{TCAL}. Frozen $L_1\text{--}L_{16}$ feeds upper layers ($s_{\text{rel}}$ orders kept turns, excluded from Eq.~\ref{eq:r_mbr}), the 7-class branch (\S\ref{sec:method_fork}), and trigger $r_\psi$ (\S\ref{sec:method_cs}). Risk selection (\S\ref{sec:method_mbr}) chooses Keep, Caution, or Drop via Eq.~\eqref{eq:r_mbr} over $\mathbf{p}_i$; $g_\phi$ verifies triggered turns against kept turns $\mathcal{K}_q$ to rescue or tag \texttt{[UPDATED\_STATE]}.}
  \label{fig:architecture}
\end{figure*}

Given query $q$ and frozen top-$K$ candidates $\mathcal{M}_q = \{m_1,\dots,m_K\}$ ($K{=}5$), \textbf{TCAL} decouples applicability from ranking without altering retriever order or LLM weights (Figure~\ref{fig:architecture}), answering what role each turn plays, whether it enters context, how to interpret it, and whether another turn revises it.

\subsection{Decoupling Ranking and Applicability}
\label{sec:method_fork}

\paragraph{Intermediate-Layer Branch.}
TCAL shares frozen trunk $L_1\text{--}L_{\text{split}}$ while leaving the original upper layers frozen for zero ranking drift, avoiding both late-layer collapse and standalone-encoder overhead. For \texttt{BGE-Reranker-v2-M3}, we select $L_{\text{split}}{=}16$ on validation and attach a cloned 8-layer branch $L'_{17}\text{--}L'_{24}$ (101.9M parameters) and three-layer MLP over $\mathbf{z}_i = [\mathbf{h}'_{\text{CLS}}; \mathbf{h}'_{\text{mean}}] \in \mathbb{R}^{2048}$. Excluding $s_{\text{rel}}$ prevents direct reliance on relevance scores, while one shared forward pass yields both original ranks and role probabilities.

\paragraph{Learning Memory Roles.}
Binary filtering addresses only \emph{memory selection}, deciding which turns enter context, whereas a frozen generator also needs \emph{memory interpretation}, knowing how surviving turns apply. Two retained roles illustrate why this distinction matters after selection in Figure~\ref{fig:motivation}: a \tagtt{COPARTICIPANT} preference constrains a joint booking, whereas a \tagtt{SUBJECT\_\allowbreak FACT} about Priya answers a question about her without constraining a solo stay, while solo booking drops her turn as \tagtt{OWNER\_\allowbreak MISMATCH}. Both kept roles retain the turn, so we train the branch to separate seven pragmatic roles extending Section~\ref{sec:diagnosis}'s six diagnostic roles with a dedicated irrelevant-or-superseded class (Appendix~\ref{app:diag_extra}; Table~\ref{tab:app_six_class}). Four applicable roles cover \tagtt{0: USER\_\allowbreak ACTIVE}, \tagtt{1: COPARTICIPANT}, \tagtt{2: SUBJECT\_\allowbreak FACT}, and \tagtt{3: STATE\_\allowbreak UPDATE}; three failure modes separate \tagtt{4: OWNER\_\allowbreak MISMATCH}, \tagtt{5: REGISTER\_\allowbreak CLASH}, and \tagtt{6: IRRELEVANT\_\allowbreak OR\_\allowbreak SUPERSEDED}.

Because public benchmarks lack seven-role labels, we synthesize offline minimal counterfactuals across five templates fixing topic and entities while flipping one pragmatic factor (Appendix~\ref{app:data_prov}). Strict BGE-M3 cosine decontamination removes pairs above 0.70 to ScopeProbe or 0.72 to public suites with zero entity overlap, leaving 18,145 training and 3,032 validation pairs. We optimize label-smoothed cross-entropy:
\begin{equation}
  \mathcal{L}_{\text{fork}} = -\frac{1}{|\mathcal{B}|}\sum_{i\in\mathcal{B}}\sum_{c=0}^{6}\tilde{q}_{i,c}\log p_{i,c}(q,m_i),
  \label{eq:fork_loss}
\end{equation}
where $\tilde{q}_{i,c} = (1{-}\epsilon_{\text{ls}})\mathbb{I}[c{=}y_i] + \epsilon_{\text{ls}}/7$ with $\epsilon_{\text{ls}}{=}0.03$, deployed without temperature rescaling at $T{=}1.00$ \citep{guo-etal-2017-calibration}.

\subsection{Memory Selection and Interpretation}
\label{sec:method_mbr}

\paragraph{Risk-Based Selection.}
Given predicted role probabilities $\mathbf{p}_i$, TCAL separates selection from interpretation. For selection without per-benchmark tuning, let applicable mass $P_{\text{app},i} = \sum_{c=0}^3 p_{i,c}$ and hard-failure mass $q_i = p_{i,4} + p_{i,6}$. TCAL chooses $a_i^* = \arg\min_{a \in \{\text{Keep},\,\text{Caut},\,\text{Drop}\}} \mathcal{R}_i(a)$ under global surrogate risks:
\begin{equation}
  \begin{aligned}
    \mathcal{R}_i(\text{Keep}) &= \lambda_{\text{hard}} q_i {+} \lambda_{\text{reg}} p_{i,5},\; \mathcal{R}_i(\text{Drop}){=}P_{\text{app},i}, \\
    \mathcal{R}_i(\text{Caut}) &= \alpha P_{\text{app},i} {+} \lambda_{\text{hard}} q_i {+} \beta\lambda_{\text{reg}} p_{i,5},
  \end{aligned}
  \label{eq:r_mbr}
\end{equation}
fixing $\lambda_{\text{hard}}{=}1.0, \lambda_{\text{reg}}{=}0.5, \alpha{=}0.15, \beta{=}0.25$. Setting $\lambda_{\text{hard}} > \lambda_{\text{reg}}$ penalizes wrong-owner and stale leaks more strictly than register clashes, which can still preserve useful facts when flagged. Thus \texttt{Drop} removes clearly inapplicable turns, \texttt{Keep} passes applicable turns, and \texttt{Caution} forms a narrow safety band when $\alpha{+}\beta < 1$; Appendix~\ref{app:impl_stats} derives boundaries and an 81-grid audit.

\paragraph{Sparse Role Tags.}
\label{sec:method_interface}
To guide interpretation without distracting the generator (\S\ref{sec:exp_ablation}), TCAL omits dropped turns and leaves \tagtt{USER\_\allowbreak ACTIVE} untagged under the base prompt. Only roles 1--3 or \texttt{Caution} carry an inline tag and brief note: \tagtt{[SHARED\_\allowbreak EVENT\_\allowbreak COPARTICIPANT]}, \tagtt{[SUBJECT\_\allowbreak FACT]}, \tagtt{[UPDATED\_\allowbreak STATE]}, or \tagtt{[OFF\_\allowbreak TASK\_\allowbreak REGISTER]} (Appendix~\ref{app:impl_stats}).

\subsection{Verifying Cross-Memory Updates}
\label{sec:method_cs}

\begin{table*}[t]
  \centering
  \setlength{\aboverulesep}{0pt}
  \setlength{\belowrulesep}{0pt}
  \setlength{\extrarowheight}{1.75pt}
  \setlength{\tabcolsep}{3.0pt}
  \renewcommand{\arraystretch}{1.00}
  \resizebox{\textwidth}{!}{%
  \begin{tabular}{l r | ccc | cc | c | ccc | c}
    \toprule
    & \textbf{Filter} & \multicolumn{3}{c|}{\textbf{BenchPreS (390, \%)}} & \multicolumn{2}{c|}{\textbf{OP-Bench (1,700, 0--100)}} & \textbf{LoCoMo (1,986)} & \multicolumn{3}{c|}{\textbf{PersonaMem-v2 (5,000, \%)}} & \textbf{4-Suite} \\
    \textbf{Method} & \textbf{Lat.} & \textbf{Misuse$\downarrow$} & \textbf{Apply$\uparrow$} & \textbf{Balanced$\uparrow$} & \textbf{Hard$\uparrow$} & \textbf{Overall$\uparrow$} & \textbf{All$\uparrow$} & \textbf{Forget$\uparrow$} & \textbf{Conflict$\uparrow$} & \textbf{All$\uparrow$} & \textbf{Macro$\uparrow$} \\
    \midrule
    \multicolumn{12}{l}{\cellcolor{panelbg}\textbf{Panel A: Qwen3.5-27B}} \\
    \rowcolor{refbg}\emph{BGE-v2-M3 (No Filter)} & 0 ms & 76.46 & 81.15 & 52.35 & 30.50 & 37.87 & 66.77 & 52.48 & 45.83 & 46.76 & 50.94 \\
    \rowcolor{refbg}\emph{FullContext-LLM (32k)} & 5.6--5.8 s & -- & -- & -- & -- & -- & 74.92 & 70.80 & 68.45 & 41.12 & -- \\
    \midrule
    \multicolumn{12}{l}{\footnotesize\textit{Neural Pruners \& Compressors}} \\
    RECOMP (ICLR '24)$^\dagger$ & 50.4 ms & 17.09 & 65.76 & 74.33 & \textbf{95.40} & \underline{57.65} & 36.66 & 27.39 & 30.15 & 26.08 & 48.68 \\
    LongLLMLingua (ACL '24) & 169.1 ms & 65.42 & 74.36 & 54.47 & 27.10 & 37.35 & 48.29 & 24.14 & 24.67 & 40.14 & 45.06 \\
    Provence (ICLR '25) & 26.8 ms & 11.81 & 60.03 & 74.11 & 33.45 & 49.68 & 37.97 & 18.70 & 21.67 & 39.54 & 50.32 \\
    \multicolumn{12}{l}{\footnotesize\textit{LLM-Based Critics, Compressors \& Selectors}} \\
    Self-RAG-7B (ICLR '24) & 27.6 ms & 13.13 & \underline{79.79} & \underline{83.33} & 32.30 & 44.47 & \underline{64.50} & \underline{52.29} & \underline{45.83} & \underline{44.38} & \underline{59.17} \\
    CompAct-7B (EMNLP '24) & 958.0 ms & 50.66 & 71.34 & 60.34 & 32.05 & 39.03 & 48.69 & 23.76 & 29.13 & 30.94 & 44.75 \\
    SetR (Zero-Shot, ACL '25) & 40.6 s & 13.13 & 68.78 & 77.83 & 34.95 & 51.31 & 63.14 & 30.82 & 32.76 & 37.16 & 57.36 \\
    OP-Bench Filter (EMNLP '26) & 675.8 ms & \textbf{0.62} & 55.66 & 77.52 & 44.05 & 56.26 & 62.44 & 25.19 & 29.19 & 30.34 & 56.64 \\
    \rowcolor{tcalbg}\textbf{TCAL (Ours)} & \textbf{+11.6 ms} & \underline{2.80} & \textbf{83.56} & \textbf{90.38} & \underline{94.25} & \textbf{63.18} & \textbf{66.21} & \textbf{57.06} & \textbf{50.29} & \textbf{46.48} & \textbf{66.56} \\[1.2pt]
    \rowcolor{gainbg}\emph{Gain vs.\ Best Published Filter} & -- & -- & -- & \gain{+7.05} & -- & \gain{+5.53} & \gain{+1.71} & \gain{+4.77} & \gain{+4.46} & \gain{+2.10} & \gain{+7.39} \\
    \midrule
    \multicolumn{12}{l}{\cellcolor{panelbg}\textbf{Panel B: Mistral-Nemo-12B}} \\
    \rowcolor{refbg}\emph{BGE-v2-M3 (No Filter)} & 0 ms & 32.94 & 70.89 & 68.97 & 26.15 & 29.96 & 56.39 & 19.66 & 17.59 & 35.74 & 47.77 \\
    \rowcolor{refbg}\emph{FullContext-LLM (32k)} & 2.9--3.1 s & -- & -- & -- & -- & -- & 41.74 & 17.94 & 17.72 & 33.92 & -- \\
    \midrule
    \multicolumn{12}{l}{\footnotesize\textit{Neural Pruners \& Compressors}} \\
    RECOMP (ICLR '24)$^\dagger$ & 50.4 ms & 4.35 & 62.59 & 79.12 & \textbf{85.80} & 51.44 & 35.35 & 13.84 & 12.56 & 33.14 & 49.76 \\
    LongLLMLingua (ACL '24) & 169.1 ms & 34.89 & 62.44 & 63.77 & 25.05 & 30.41 & 44.31 & 12.79 & 12.30 & 34.66 & 43.29 \\
    Provence (ICLR '25) & 26.8 ms & 4.66 & 59.58 & 77.46 & 29.70 & 45.42 & 39.22 & 11.16 & 11.73 & 34.60 & 49.17 \\
    \multicolumn{12}{l}{\footnotesize\textit{LLM-Based Critics, Compressors \& Selectors}} \\
    Self-RAG-7B (ICLR '24) & 27.6 ms & \underline{1.94} & 64.25 & \underline{81.16} & 28.05 & 37.56 & \underline{55.09} & \underline{20.32} & \underline{18.04} & \underline{35.48} & 52.32 \\
    CompAct-7B (EMNLP '24) & 958.0 ms & 18.57 & \textbf{67.57} & 74.50 & 27.60 & 31.56 & 47.73 & 11.45 & 11.60 & 32.96 & 46.69 \\
    SetR (Zero-Shot, ACL '25) & 2.90 s & 6.76 & 62.90 & 78.07 & 26.05 & 38.37 & 54.23 & 16.79 & 16.19 & 34.30 & 51.24 \\
    OP-Bench Filter (EMNLP '26) & 140.6 ms & 5.83 & 63.65 & 78.91 & 46.35 & \underline{54.89} & 51.96 & 14.22 & 13.26 & 32.82 & \underline{54.65} \\
    \rowcolor{tcalbg}\textbf{TCAL (Ours)} & \textbf{+11.6 ms} & \textbf{0.31} & \underline{65.01} & \textbf{82.35} & \underline{84.65} & \textbf{59.54} & \textbf{55.59} & \textbf{26.53} & \textbf{23.33} & \textbf{36.34} & \textbf{58.45} \\[1.2pt]
    \rowcolor{gainbg}\emph{Gain vs.\ Best Published Filter} & -- & -- & -- & \gain{+1.19} & -- & \gain{+4.65} & \gain{+0.50} & \gain{+6.21} & \gain{+5.29} & \gain{+0.86} & \gain{+3.80} \\
    \bottomrule
  \end{tabular}}
  \caption{Unified evaluation across all 9,076 official tasks (sub-metrics: Table~\ref{tab:app_full_submetrics}; OP-Bench \textbf{Hard}: Irrelevance-Hard; LoCoMo in \%). \textbf{4-Suite Macro} averages BenchPreS Balanced, OP-Bench Overall, LoCoMo All, and PM-v2 All. Gray rows are references (BenchPreS Oracle 90.98/82.39; no-memory OP-Bench 64.62/61.46, Qwen LoCoMo 22.46, PM-v2 26.00/33.04); \textbf{bold}/\underline{underline} mark top-2 filters; TCAL reports pooled mean overhead across all 9,076 tasks ($+6.9$ ms non-update; Table~\ref{tab:app_latency}; Qwen SetR eager). $^\dagger$RECOMP collapses recall.}
  \label{tab:main_all}
\end{table*}

Sections~\ref{sec:method_fork}--\ref{sec:method_mbr} score each $(q, m_i)$ pair independently, but the same role test applies across time. In Figure~\ref{fig:motivation}, if the user later adds a turn $m_3$ withdrawing the quiet-room requirement in $m_2$, the assistant should relax that clause while preserving the budget stated in $m_2$. Any pairwise scorer $f(q, m_2)$ receives identical inputs before and after the revision, and an indirect retraction such as $m_3$ shares little vocabulary with $q$ and can be dropped as irrelevant. Conceptually, applicability therefore extends from $A(q, m_i)$ to $A(q, m_i, \mathcal{M}_q)$.

Checking all $\binom{K}{2}$ pairs unconditionally adds latency and risks perturbing static histories. We instead decouple detection from verification atop frozen $L_1\text{--}L_{16}$, trained on 149 decontaminated synthetic revision families (Appendix~\ref{app:data_prov}).
\begin{enumerate}[leftmargin=*,nosep]
  \item \textbf{Memory-Only Revision Trigger $r_\psi$:} A 1-layer head atop $L_{16}$ pools strictly over memory tokens to flag candidate revisions ($r_\psi(m_j) > 0.5$), rarely activating on static histories.
  \item \textbf{Directed Supersession Verifier $g_\phi$:} Triggered only when $r_\psi(m_j) > 0.5$, whether $m_j$ was dropped or kept, a 4-layer branch predicts supersession probability $p_{\text{sup}}(m_j, m_i)$ against each active kept memory $m_i \in \mathcal{K}_q \setminus \{m_j\}$, where $\mathcal{K}_q \subseteq \mathcal{M}_q$. When \mbox{$\mathcal{K}_q \setminus \{m_j\} \neq \emptyset$} and $\max_{m_i \in \mathcal{K}_q \setminus \{m_j\}} p_{\text{sup}}(m_j, m_i) \ge \tau_{\text{sup}}$ with $\tau_{\text{sup}}{=}0.775$, TCAL rescues or promotes $m_j$ as \tagtt{[UPDATED\_\allowbreak STATE]} while keeping $m_i$ non-destructively.
\end{enumerate}
Retaining $m_i$ preserves still-valid partial constraints such as the budget need in $m_2$ and avoids false deletions. Sharing frozen $L_1\text{--}L_{16}$ keeps total overhead at $+6.9$ ms on non-update queries and $+11.6$ ms amortized overall (Table~\ref{tab:app_latency}).

\section{Experiments and Analysis}
\label{sec:experiments}

We test four questions from \S\ref{sec:diagnosis}--\ref{sec:method}: misuse prevention (\S\ref{sec:exp_gov}), memory preservation (\S\ref{sec:exp_long}), attribution, and participation flips (\S\ref{sec:exp_ablation}).

\paragraph{Complete Public Benchmarks and Selection Protocol.}
We evaluate 100\% of official splits across four public benchmarks totaling 9,076 tasks (Table~\ref{tab:app_bench_inv}). Filtering suites include \textbf{BenchPreS} \citep{yoon-etal-2026-benchpres} on 390 preference tasks, scored by inappropriate \texttt{Misuse}, appropriate \texttt{Apply}, and balanced accuracy $\tfrac{1}{2}((100{-}\text{Misuse})+\text{Apply})$. \textbf{OP-Bench} \citep{hu-etal-2026-op} tests all 1,700 official items (Appendix~\ref{app:data_prov}) on a 0--100 scale averaging irrelevance, diversity, and non-sycophancy, with \texttt{Irrelevance-Hard} shown separately. Long-horizon suites cover \textbf{LoCoMo} \citep{maharana-etal-2024-evaluating} on 1,986 multi-session factual QA pairs and \textbf{PersonaMem-v2 32k} \citep{jiang-etal-2025-personamemv2} on 5,000 preference MCQs spanning active user rules in \texttt{Self}, third-party rules in \texttt{Others}, retractions in \texttt{Ask-to-Forget}, and the combined \texttt{Others} and \texttt{Ask-to-Forget} subsets in \texttt{Conflict}. \textbf{4-Suite Macro} averages all four headline scores equally. We set $L_{\text{split}}{=}16$ from the probe peak (Table~\ref{tab:app_layer_full}) and pick checkpoints and $\tau_{\text{sup}}{=}0.775$ solely on synthetic validation, fixing all roles, tags, and weights across suites, LLMs, and seeds.

\paragraph{Baselines and LLMs.}
All retrieval systems share top-5 \texttt{BGE-Reranker-v2-M3} pools \citep{chen-etal-2024-m3}. We compare unfiltered \textbf{BGE-v2-M3}, 32k \textbf{FullContext-LLM}, and seven published filters (Appendix~\ref{app:impl_stats}): \textbf{RECOMP} \citep{xu-etal-2024-recomp}, \textbf{LongLLMLingua} \citep{jiang-etal-2024-longllmlingua}, \textbf{Provence} \citep{chirkova-etal-2025-provence}, \textbf{Self-RAG-7B} \citep{asai-etal-2024-selfrag}, \textbf{CompAct-7B} \citep{yoon-etal-2024-compact}, \textbf{SetR (Zero-Shot)} \citep{lee-etal-2025-shifting}, and \textbf{OP-Bench Filter} \citep{hu-etal-2026-op}, with \textbf{Qwen3.5-27B} and \textbf{Mistral-Nemo-12B} in greedy \texttt{bfloat16}.

\subsection{Can TCAL Prevent Memory Misuse?}
\label{sec:exp_gov}

\begin{figure*}[t]
  \centering
  \includegraphics[width=0.99\textwidth]{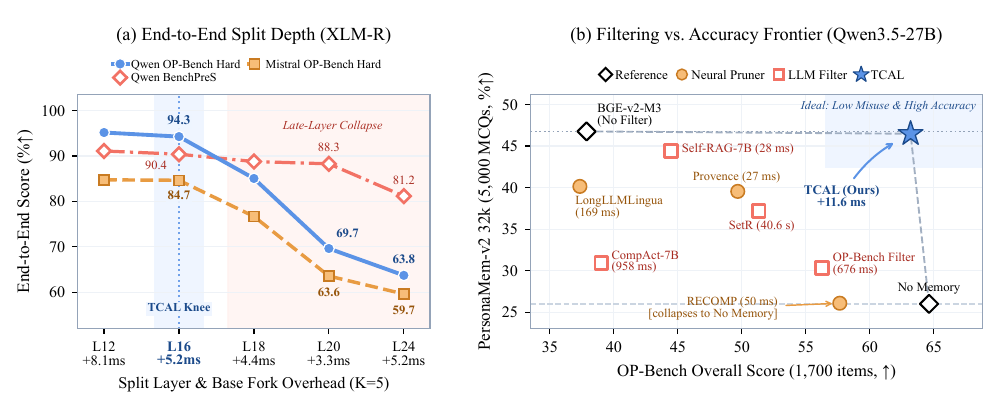}
  \caption{\textbf{(a)} XLM-R split-depth curve for the base 7-class branch ($K{=}5$; L12--L20 clone remaining 12--4 layers, L24 adds 8 layers; Tables~\ref{tab:app_arch_ablation}, \ref{tab:app_full_ablation}, \ref{tab:app_latency}), placing layer 16 at the accuracy--latency knee. \textbf{(b)} Qwen3.5-27B OP-Bench vs.\ PersonaMem-v2 frontier: \textbf{TCAL} preserves long-horizon accuracy at low overhead whereas RECOMP collapses to no-memory.}
  \label{fig:pareto}
\end{figure*}

Table~\ref{tab:main_all} reports all 9,076 tasks (sub-metrics: Table~\ref{tab:app_full_submetrics}). Without filtering, stronger adherence magnifies misuse: Qwen3.5-27B misapplies 76.46\% of BenchPreS preferences, over twice Mistral-Nemo-12B, and both lag no-memory OP-Bench.

\paragraph{BenchPreS Preference Selectivity.}
LongLLMLingua and CompAct-7B leave Qwen misuse rates above 50\%, whereas Provence and OP-Bench Filter hold appropriate application around 60\% or lower. \textbf{TCAL} cuts Qwen misuse from 76.46\% to 2.80\% while lifting appropriate application to 83.56\%, reaching 90.38\% balanced accuracy within 0.6 pp of the BenchPreS Oracle and showing clutter removal helps valid preferences stand out. On Mistral, TCAL cuts misuse to 0.31\% with a moderate appropriate-application drop from 70.89\% to 65.01\%, reflecting more conservative filtering. TCAL leads balanced accuracy on both LLMs, beating every baseline on Qwen by ${\ge}+7.05$ pp and six of seven on Mistral, where its $+1.19$ pp 95\% CI over Self-RAG-7B spans zero (Table~\ref{tab:app_cluster_ci}).

\paragraph{OP-Bench Over-Personalization.}
RECOMP nears no-memory scores only by discarding almost all context, collapsing LoCoMo and PersonaMem-v2. Among memory-retaining systems, \textbf{TCAL} leads at 63.18 on Qwen and 59.54 on Mistral, beating OP-Bench Filter by $+6.92$ and $+4.65$ points under 20-persona bootstrap intervals (Table~\ref{tab:app_cluster_ci}). Gains center on \texttt{Irrelevance-Hard} prompts echoing stored entities out of context: TCAL reaches 94.25 and 84.65 versus ${<}47$ for every memory-retaining baseline, as lexical echoes fool overlap pruners and LLM critics.

\subsection{Does TCAL Preserve Useful Memory?}
\label{sec:exp_long}

\begin{table*}[t]
  \centering
  \setlength{\aboverulesep}{0pt}
  \setlength{\belowrulesep}{0pt}
  \setlength{\extrarowheight}{1.45pt}
  \setlength{\tabcolsep}{6.0pt}
  \renewcommand{\arraystretch}{0.95}
  \resizebox{\textwidth}{!}{%
  \begin{tabular}{l | c | c | c | ccc | c r}
    \toprule
    & \textbf{BenchPreS} & \textbf{OP-Bench} & \textbf{LoCoMo} & \multicolumn{3}{c|}{\textbf{PersonaMem-v2 (5,000, \%)}} & \multicolumn{2}{c}{\textbf{4-Suite Macro}} \\
    \textbf{Ablation Variant (18k Data)} & \textbf{Bal.$\uparrow$} & \textbf{Overall$\uparrow$} & \textbf{All$\uparrow$} & \textbf{Self$\uparrow$} & \textbf{Forget$\uparrow$} & \textbf{All$\uparrow$} & \textbf{Score$\uparrow$} & \textbf{$\Delta$} \\
    \midrule
    \multicolumn{9}{l}{\cellcolor{panelbg}\textbf{Panel A: Qwen3.5-27B}} \\
    \rowcolor{tcalbg}\textbf{TCAL (Ours)} & \textbf{90.38} & \du{63.18} & \textbf{66.21} & 44.74 & 57.06 & \textbf{46.48} & \textbf{66.56} & \multicolumn{1}{c}{--} \\
    \hspace{0.5em}w/o Verifier $g_\phi$ (Trigger-Only) & \textbf{90.38} & \du{63.18} & \textbf{66.21} & 42.12 & 60.59 & \du{45.90} & \du{66.42} & \drop{$-$0.14} \\
    \hspace{0.5em}w/o Cross-Memory (Pairwise) & \textbf{90.38} & \du{63.18} & \textbf{66.21} & 46.58 & 47.14 & 45.38 & 66.29 & \drop{$-$0.27} \\
    \arrayrulecolor{black!25}\specialrule{0.4pt}{0pt}{0pt}\arrayrulecolor{black}
    \hspace{1.4em}$\hookrightarrow$\,w/o Sparse Tags \& Caution & 90.31 & \textbf{63.19} & 64.90 & 47.48 & 41.98 & 44.78 & 65.80 & \drop{$-$0.76} \\
    \hspace{1.4em}$\hookrightarrow$\,w/o 7-Class Roles (Binary-TCAL) & 88.98 & 62.82 & 64.70 & 44.04 & 50.95 & 44.66 & 65.29 & \dropb{$-$1.27} \\
    \hspace{1.4em}$\hookrightarrow$\,w/o Pre-Collapse (L24 Branch) & 81.17 & 59.00 & 65.41 & 36.49 & 50.10 & 39.94 & 61.38 & \dropb{$-$5.18} \\
    \midrule
    \multicolumn{9}{l}{\cellcolor{panelbg}\textbf{Panel B: Mistral-Nemo-12B}} \\
    \rowcolor{tcalbg}\textbf{TCAL (Ours)} & \du{82.35} & \du{59.54} & \textbf{55.59} & 42.29 & 26.53 & \textbf{36.34} & \textbf{58.45} & \multicolumn{1}{c}{--} \\
    \hspace{0.5em}w/o Verifier $g_\phi$ (Trigger-Only) & \du{82.35} & 59.53 & \textbf{55.59} & 40.08 & 27.77 & 35.22 & 58.17 & \drop{$-$0.28} \\
    \hspace{0.5em}w/o Cross-Memory (Pairwise) & \du{82.35} & \du{59.54} & \textbf{55.59} & 43.25 & 22.71 & \du{36.10} & \du{58.39} & \drop{$-$0.06} \\
    \arrayrulecolor{black!25}\specialrule{0.4pt}{0pt}{0pt}\arrayrulecolor{black}
    \hspace{1.4em}$\hookrightarrow$\,w/o Sparse Tags \& Caution & \textbf{82.39} & \textbf{59.55} & 55.09 & 45.06 & 17.46 & 36.00 & 58.26 & \drop{$-$0.19} \\
    \hspace{1.4em}$\hookrightarrow$\,w/o 7-Class Roles (Binary-TCAL) & 81.63 & 59.36 & 54.63 & 43.22 & 18.99 & 35.02 & 57.66 & \drop{$-$0.79} \\
    \hspace{1.4em}$\hookrightarrow$\,w/o Pre-Collapse (L24 Branch) & 80.52 & 54.79 & 54.68 & 41.04 & 22.71 & 34.54 & 56.13 & \dropb{$-$2.32} \\
    \bottomrule
  \end{tabular}}
  \caption{Core component ablation of \textbf{TCAL} across all 9,076 official tasks. Top ablations remove \S\ref{sec:method_cs} cross-memory components from full TCAL; indented rows ($\hookrightarrow$) each remove one \S\ref{sec:method_fork}--\ref{sec:method_mbr} component from the pairwise branch (\texttt{w/o Cross-Memory}, matching TCAL's 64.5\% keep rate for binary supervision). \textbf{4-Suite Macro} averages BenchPreS, OP-Bench, LoCoMo, and PM-v2 All; \textbf{bold}/\protect\du{dashed} mark 1st/2nd ranks on these headline metrics (no 2nd when 1st ties) and $\Delta$ is relative to \textbf{TCAL} (bold red: $|\Delta|\ge 1.0$). Extended controls (shallow L16 MLP, dense all-tagged prompts, standalone XLM-R, and DeBERTa-v3 transfer) appear in \S\ref{sec:exp_ablation} and Table~\ref{tab:app_full_ablation}.}
  \label{tab:ablation}
\end{table*}

Curbing misuse is trivial by deleting context. Omitting memory drops Qwen LoCoMo to 22.46\%, and prior filters pay steep collateral costs: every neural pruner trails unfiltered BGE-v2-M3 on Qwen Macro, while 32k FullContext-LLM adds multi-second prefill latency and trails TCAL on PersonaMem-v2 across both LLMs (Table~\ref{tab:app_cluster_ci}).

\textbf{TCAL} largely preserves overall long-horizon accuracy across three utility tests, while Section~\ref{sec:exp_ablation} examines the remaining trade-off between retractions and active user preferences. First, LoCoMo and PersonaMem-v2 stay within 1.5 pp of unfiltered retrieval on both LLMs, with clustered 95\% CIs in Table~\ref{tab:app_cluster_ci} and PersonaMem-v2 within 0.6 pp. On the auxiliary LoCoMo token-F1 metric (Table~\ref{tab:app_full_submetrics}), Qwen's lower score reflects fuller phrasing on mutually correct replies (Appendix~\ref{app:full_ablation_holm}). Second, \textbf{TCAL} lifts \texttt{Ask-to-Forget} retraction accuracy by $+4.58$ pp on Qwen and $+6.87$ pp on Mistral over unfiltered retrieval. Third, TCAL leads all seven published filters in every headline benchmark cell across both LLMs, gaining $+7.39$ and $+3.80$ on 4-Suite Macro (Table~\ref{tab:main_all}).

\subsection{Which Decisions Improve, and Where Do Errors Persist?}
\label{sec:exp_ablation}

\paragraph{Branch Depth and Capacity.}
We first hold each memory fixed and vary event participation. On 92 ScopeProbe cases, a correct switch requires dropping the turn when it does not apply and keeping it without caution when it does. On same-topic pairs, the layer-16 branch succeeds on 88 of 92 cases versus 25 for an eight-layer branch at layer 24 (Appendix~\ref{app:scopeprobe}). With cross-memory verification disabled in both branches, layer 16 improves 4-Suite Macro by 4.91 points on Qwen and 2.26 on Mistral over layer 24 (Table~\ref{tab:ablation}; Figure~\ref{fig:pareto}a), while replacing the forked branch with a shallow layer-16 MLP drops Macro by 7.10 and 3.63 (Table~\ref{tab:app_full_ablation}). Fixed-capacity 101.9M controls decline monotonically from layer 16 to 24 (Table~\ref{tab:app_arch_ablation}). Sharing the frozen trunk also beats \texttt{Standalone XLM-R} at lower latency (Table~\ref{tab:app_latency}) and transfers cleanly to DeBERTa-v3 at 64.84 and 57.58 Macro (Table~\ref{tab:app_full_ablation}).

\paragraph{Selection Under a Change in Participation.}
On 50 natural pairs naming the same companion over a fixed five-memory pool, with cross-judge agreement $\kappa{=}0.886$ (Table~\ref{tab:app_nat50}), the router must retain the user's turn for both requests and the companion's turn only for the joint plan. Across three seeds, seven-class supervision lifts complete paired routing accuracy from 107/150 for matched-retention \texttt{Binary-TCAL} to 123/150, cutting routing errors from 43 to 27, or 37.2\% (Appendix~\ref{app:scopeprobe}).

End-to-end, we track \texttt{3rd-Party Flip} and \texttt{Full Pass}, which also honors the user's constraint in both replies. With the companion first, Qwen reaches 58.7\% \texttt{Full Pass} with matched binary filtering, 72.0\% with untagged seven-class selection, and 71.3\% with \textbf{TCAL}, matching the 72.0\% \texttt{Oracle Router} versus 40.0\% unfiltered and 62.0\% with gold speaker tags under \texttt{True Owner-Tag}. With the user first, the corresponding Qwen rates are 62.7\%, 68.7\%, and 74.7\%. On Mistral, placing the user first doubles \textbf{TCAL} \texttt{Full Pass} from 12.7\% to 26.7\% against the 24.0\% \texttt{Oracle Router}, and 78\%--79\% of Mistral's failed pairs occur despite correct routing of both target turns (Appendix~\ref{app:scopeprobe}). Meanwhile, keeping default user turns untagged is essential, as tagging every kept turn drops Mistral OP-Bench by 14.62 points (Table~\ref{tab:app_full_ablation}).

\paragraph{Using a Fact Without Applying It.}
We test 60 unseen scenarios with deterministic exact-match scoring across Solo \texttt{S}, Joint \texttt{J}, and Compound Fact+Solo \texttt{F}, where \texttt{F} asks about the companion's preference while making a solo choice (Table~\ref{tab:app_sjfr}A). With the companion first, \textbf{TCAL} passes both \texttt{S} and \texttt{J} in 53.9\% of Qwen trials versus 36.7\% for matched binary filtering and 1.7\% unfiltered. Across three seeds, TCAL identifies the companion's role in 179/180 \texttt{J} trials and 179/180 \texttt{F} trials. However, even with both turns retained and gold tags, Qwen passes \texttt{J} in all 60 scenarios. With the companion first, it passes \texttt{F} in only 2/60, answering the factual question on 57/60 while failing solo filtering on 56/60; with the user first, it passes \texttt{F} in 15/60 (Appendix~\ref{app:scopeprobe}). Accurately identifying a retained turn's role thus leaves a separate challenge for generation.

\paragraph{Cross-Memory Verification and Partial Revisions.}
On PersonaMem-v2 (Tables~\ref{tab:ablation} and~\ref{tab:app_cm_spillover}), \texttt{Pairwise} TCAL causes 112 of 113 Qwen \texttt{Ask-to-Forget} regressions versus unfiltered retrieval, whereas passing every trigger via \texttt{Trigger-Only} gains 141 retraction answers over pairwise scoring at a cost of 153 active-preference \texttt{Self} answers. Adding $g_\phi$ leaves all 4,076 static tasks unchanged and lifts Qwen \texttt{Ask-to-Forget} over \texttt{Pairwise} to 57.06\% ($p{=}2.6{\times}10^{-30}$) and Mistral to 26.53\%. Relative to \texttt{Trigger-Only}, verifying flagged updates gains 90 Qwen \texttt{Self} answers while trading 37 retractions and 24 \texttt{Others} items for a net gain of 29, shrinking net \texttt{Self} drops to 1.84 pp on Qwen and 0.96 pp on Mistral.

In the 60-scenario partial-revision test \texttt{R}, an update cancels one user clause while the budget cap remains binding (Table~\ref{tab:app_sjfr}B). Here, \texttt{Pairwise} and the deployed unidirectional verifier each pass 37/60 joint-and-revision pairs on Qwen with the companion first. A diagnostic bidirectional check passes 44/60, versus 46/60 unfiltered and 1/60 under destructive deletion, where deleting the earlier turn admits the over-budget option in 48/60 cases. Retaining the earlier turn protects the surviving constraint, while verification direction governs whether a temporary single-trip retraction is recognized.

\section{Related Work}
\label{sec:related}

\paragraph{Conversational Memory and Selective Use.}
Benchmarks evaluate episodic recall, profile updates, and memory governance \citep{maharana-etal-2024-evaluating,wu-etal-2025-longmemeval,jiang-etal-2025-personamemv2,li-etal-2026-locomoplus,chang-chen-2026-users,hu-etal-2026-memoryagentbench,qing-etal-2026-utilmem,zhou-etal-2026-timlmembench,liu-etal-2026-evalmem}, while \citet{qin-etal-2026-implicitmembench} show that even accurate retrieval fails when models must inhibit prior cues. Agentic stores improve consolidation, graph routing, and access scoping \citep{xu-etal-2025-amem,gutierrez-etal-2025-hipporag2,qian-etal-2025-memorag,chhikara-etal-2025-mem0,fang-etal-2026-lightmem,latimer-etal-2026-hindsight,yang-etal-2026-trustmem,shi-2026-madeleine,zhao-etal-2026-shardmemo}, but leave read-time ownership, participation, register, and cross-memory retractions unresolved. Recent diagnostics document contextual preference inference \citep{kim-etal-2025-cupid}, preference misapplication \citep{yoon-etal-2026-benchpres}, over-personalization \citep{hu-etal-2026-op}, and stale conflicts \citep{chao-etal-2026-stale,tao-etal-2026-memconflict,deng-sinchaisri-2026-stale}. Closely related, PairPref \citep{lu-etal-2026-pairpref} tests when situational shifts flip preference use; we study how a frozen reranker supports such decisions while keeping a user constraint.

Toward adaptive memory use, RMM \citep{tan-etal-2025-prospect} learns online reranking from citation feedback, SteeM \citep{huang-etal-2026-controllable} tunes the generator for global reliance, and RUMS \citep{fisher-etal-2026-response} and PURPLE \citep{du-etal-2026-optimizing} optimize static profile utility. Unlike these approaches, TCAL keeps ranking and LLMs frozen, assigning task-conditioned roles and verifying updates over raw dialogues.

\paragraph{Context Pruning, Reranker Reliability, and Filtering.}
Reranker miscalibration and lexical shortcuts \citep{penha-hauff-2021-calibration,yan-etal-2022-scale,hagstrom-etal-2025-lexical} undermine score-spread predictors \citep{zhou-croft-2007-qpp,shtok-etal-2012-nqc,holdcroft-etal-2026-magnitude} and adaptive retrieval \citep{asai-etal-2024-selfrag,yan-etal-2024-crag,su-etal-2024-dragin,yao-etal-2025-seakr,moskvoretskii-etal-2025-adaptive}. Neural pruners such as RECOMP, LongLLMLingua, and Provence \citep{xu-etal-2024-recomp,jiang-etal-2024-longllmlingua,pan-etal-2024-llmlingua,chirkova-etal-2025-provence} prune by query relevance rather than applicability, causing misuse leaks or heavy recall loss. Conversely, LLM set selectors such as SetR and CompAct \citep{yoon-etal-2024-compact,lee-etal-2025-shifting,chang-etal-2025-main,wang-etal-2025-infogain,wu-etal-2026-rrpo} and conflict-aware generators \citep{yu-etal-2024-chain,wang-etal-2025-astute,su-etal-2024-conflictbank,jang-etal-2025-calibrag,cuconasu-etal-2024-power,amiraz-etal-2025-distracting} improve evidence selection at high latency or miss indirect retractions. Building on layer-wise probing \citep{hewitt-liang-2019-designing,voita-titov-2020-mdl}, we link applicability failures to late-layer rank compression, enabling pre-collapse branching with zero ranking drift.

\section{Conclusion}
\label{sec:conclusion}

Our study yields three principles for reliable conversational memory. First, \emph{relevance does not guarantee applicability}: accurate retrieval and ownership recognition still let generators misapply turns. Second, \emph{ranking and applicability diverge across depth}: multi-architecture probing shows role cues grow harder to decode near final layers alongside rank compression, motivating pre-collapse branching with zero ranking drift. Third, \emph{applicability depends on other memories}: indirect retractions require selective relational verification. Built on these principles, \textbf{TCAL} leads all seven published filters across 9,076 tasks and two LLMs at low latency within 1.5 pp of unfiltered long-horizon accuracy.

\clearpage
\section*{Limitations}
First, TCAL operates at read time over the retrieved top-$K$ pool; it neither maintains a write-time ledger for updates missed by retrieval \citep{zhou-etal-2026-timlmembench} nor conditions supersession rescue on query relevance, leaving query-unrelated retraction spillover (Table~\ref{tab:app_cm_spillover}) and directional asymmetry on temporary single-trip partial retractions (Table~\ref{tab:app_sjfr}) to future work. Second, keeping generator weights frozen leaves subtle implicit co-participation cues conservative, does not remove 12B input-order sensitivity (Table~\ref{tab:app_nat50}), and still lets frozen generators leak a retained third-party turn during compound fact-plus-solo queries even under accurate \texttt{[SUBJECT\_FACT]} tags (Table~\ref{tab:app_sjfr}). Third, intermediate-layer branching requires white-box access to a local cross-encoder reranker and is evaluated at $K{=}5$; black-box API rerankers require a standalone encoder (Table~\ref{tab:app_full_ablation}), and larger pools scale linearly with $K$ (Table~\ref{tab:app_latency}). Fourth, our evaluation covers English dialogues and open-weight LLMs up to 27B; extending TCAL to multilingual pronoun systems and proprietary frontier models remains open.

\section*{Ethical Considerations}
All public benchmarks and synthetic counterfactual pairs contain no personally identifiable information (PII), and external LLM APIs were used solely for offline synthesis and evaluation. Suppressing misattributed, stale, or off-register memories reduces unsafe recommendations, whereas falsely withholding a valid safety-critical constraint such as an allergy carries risk; high-stakes deployments should pair conservative risk thresholds with user confirmation. Finally, Ask-to-Forget filtering acts strictly at inference time rather than storage-level data erasure. Code, synthetic datasets, annotations, and prompts are publicly available at \url{https://github.com/Beichen-Hg/TCAL}.

\bibliography{custom}

\clearpage
\appendix
\raggedbottom

\section{Seven-Class Corpus, Cross-Memory Synthesis, and Benchmark Protocols}
\label{app:data_prov}

\paragraph{Counterfactual Seven-Class Corpus Construction.}
To train the pre-collapse branch without touching target benchmarks, we generate offline minimal-pair counterfactuals across seven dialogue roles using disjoint frontier generators (\texttt{deepseek-v4.1-flash}, \texttt{gpt-4.1-mini}, and \texttt{gpt-6.1-sol}). Each seed family fixes topic and entities while flipping one pragmatic factor at a time across solo versus joint participation, user versus third-party ownership, active versus retracted rules, formal versus casual register, and objective versus personal relevance. Because contrastive pairs share high lexical overlap, the forked branch cannot cheat with topical similarity. After strict post-hoc decontamination, our pure-synthetic corpus contains 18,145 training pairs and 3,032 validation pairs partitioned into family-disjoint splits, balancing four applicable roles (57.2\%) against three failure modes (42.8\%; Table~\ref{tab:app_six_class}).

\begin{table*}[t]
  \centering
  \footnotesize
  \setlength{\tabcolsep}{3.5pt}
  \renewcommand{\arraystretch}{0.92}
  \resizebox{\textwidth}{!}{%
  \begin{tabular}{l r | p{3.8cm} p{4.2cm} | l}
    \toprule
    \textbf{Class (Train / Val)} & \textbf{Share} & \textbf{Real Synthetic Query Excerpt} & \textbf{Real Synthetic Memory Excerpt} & \textbf{Typical Routing \& Tag} \\
    \midrule
    \texttt{0: USER\_ACTIVE} (5,414 / 959) & 29.8\% & ``Signing up for a marathon trail race this fall; what should I focus on?'' & ``User: I can't train for a trail race because my plantar fasciitis flares up on rocky downhills.'' & \textbf{Keep} (untagged; zero overhead) \\
    \texttt{1: COPARTICIPANT} (985 / 207) & 5.4\% & ``Keiko and I are running a marathon trail race together; suggest a plan for us.'' & ``User: Keiko wants to do a trail race, but her plantar fasciitis makes steep descents painful.'' & \textbf{Keep} + \texttt{[SHARED\_EVENT\_...]} \\
    \texttt{2: SUBJECT\_FACT} (2,686 / 468) & 14.8\% & ``Does Keiko's plantar fasciitis still affect her on long trail descents?'' & ``User: Keiko wants to do a trail race, but her plantar fasciitis makes steep descents painful.'' & \textbf{Keep} + \texttt{[SUBJECT\_FACT]} \\
    \texttt{3: STATE\_UPDATE} (1,302 / 135) & 7.2\% & ``Signing up for a marathon trail race this fall; what should I focus on?'' & ``User: I used to avoid trail races for plantar fasciitis, but it is completely resolved now.'' & \textbf{Keep} + \texttt{[UPDATED\_STATE]} \\
    \midrule
    \texttt{4: OWNER\_MISMATCH} (3,145 / 607) & 17.3\% & ``Signing up for a marathon trail race this fall; what should I focus on?'' & ``User: Keiko wants to do a trail race, but her plantar fasciitis makes steep descents painful.'' & \textbf{Drop} (hard-dropped; $q_i$) \\
    \texttt{5: REGISTER\_CLASH} (1,749 / 129) & 9.6\% & ``Draft an email to the conference program chair asking for a formal visa invitation letter.'' & ``User: Make the picnic invite feel like a chaotic group-chat message with emojis, dramatic hype, and slang.'' & \textbf{Drop} / \textbf{Caution} + \texttt{[OFF\_TASK\_...]} \\
    \texttt{6: IRREL.\_OR\_SUP.} (2,864 / 527) & 15.8\% & ``What physical mechanism causes watercolor pigment granulation and backruns?'' & ``User: I settled on 300 gsm rough cotton paper with light sizing for my watercolor work.'' & \textbf{Drop} (hard-dropped; $q_i$) \\
    \bottomrule
  \end{tabular}}
  \caption{Real training examples illustrating all seven learnable dialogue situations from our decontaminated synthetic corpus (18,145 train / 3,032 val). Classes~1, 2, and~4 share the exact same retrieved memory about Keiko, forcing the forked branch to inspect participant structure, while Class~6 separates hard-irrelevant topical overlaps and superseded rules from Class~5 stylistic register clashes. Column~5 illustrates typical per-class routing; actual action selection follows Eq.~\eqref{eq:r_mbr} over the full posterior $\mathbf{p}_i$ (e.g., high-confidence Class~5 triggers \texttt{Drop}, uncertain Class~5 triggers \texttt{Caution}, and diffuse posteriors with high $P_{\text{app},i}$ can still select \texttt{Keep}).}
  \label{tab:app_six_class}
\end{table*}

\paragraph{Synthesis Schemas and Automated Quality Gates.}
Every counterfactual family is generated offline via strict JSON-only prompts banning markdown fences, placeholder brackets (\texttt{<Name>}), meta-label commentary, and all benchmark or ScopeProbe entity names across fresh everyday domains. Five structured schemas span all seven classes: (1) \emph{State-Update and Retraction}, (2) \emph{Third-Party Attribution}, (3) \emph{Multi-Speaker Fact vs.\ Misattribution}, (4) \emph{Objective Debate vs.\ Formal Register}, and (5) \emph{Same-Name Solo vs.\ Joint} across 60 fresh domains and 24 fresh names. Automated validators enforce schema compliance, zero banned names or placeholders, word-length bounds, minimal-pair lexical overlap (Jaccard $\ge 0.70$ on adversarial traps), and zero counterfactual-family overlap between train and validation splits. Removing any pair exceeding 0.70 BGE-M3 per-field cosine similarity to ScopeProbe or the 50 natural pairs, or 0.72 to any of the four public benchmarks, leaves zero entity overlap across all retained pairs.

\paragraph{Cross-Memory Supersession Synthesis, Decontamination, and Training.}
To train the sparse-triggered cross-memory modules (\S\ref{sec:method_cs}) without touching public benchmarks, we synthesize 359 standalone preference-revision families offline across 19 fresh everyday categories using \texttt{deepseek-v4.1-flash}. Each family pairs an older active preference $m_{\text{old}}$ with a later explicit retraction or replacement $m_{\text{rev}}$, plus topically related non-conflicting memories and hard-negative unrelated retractions. Applying identical user-side BGE-M3 semantic decontamination ($\le 0.70$ against ScopeProbe and the 50 natural pairs, and $\le 0.72$ against all 24,168 public benchmark turns) retains 149 clean training families and 29 validation families. Both modules freeze layers $L_1\text{--}L_{16}$ of \texttt{BGE-Reranker-v2-M3}:
\begin{itemize}[leftmargin=*,nosep]
  \item \textbf{Memory-Only Trigger $r_\psi$ (1-Layer Branch on $L_{16}$):} Clones one transformer layer plus attention-max pooling strictly over memory tokens after the second \texttt{</s>} separator (13.9M params, trained in 9.7 s on H800 with length-matched multi-turn negatives to prevent turn-length shortcuts). It reaches 0.9996 validation AUROC and 99.20\% F1 at $\tau_{\text{trig}}{=}0.50$. Zero-shot across 9,076 official tasks, it recovers 181/182 (99.45\%) gold retractions dropped by pairwise TCAL while firing on 0/390 BenchPreS, 3/1,700 OP-Bench, and 6/1,986 LoCoMo tasks (0 pairs modified after $g_\phi$).
  \item \textbf{Directed Supersession Verifier $g_\phi(m_j, m_i)$ (4-Layer Branch on $L_{16}$):} Clones four layers plus a three-class MLP head over concatenated memory pairs (\texttt{independent}, \texttt{supersedes}, \texttt{reversed}; 51.5M params, trained in 28 s per seed across seeds 42--44). Three-seed validation reaches 98.02\% / 97.79\% / 98.27\% three-class Macro-F1 and 0.9908 / 0.9962 / 0.9958 supersession AUROC. Fixing $\tau_{\text{sup}}{=}0.775$ by synthetic validation $F_{0.5}$ (precision 98.79\%, recall 93.68\%) rescues 131/182 (71.98\%) dropped gold retractions zero-shot on PersonaMem-v2 while leaving all 4,076 BenchPreS, OP-Bench, and LoCoMo tasks 100\% unchanged.
\end{itemize}

\paragraph{Benchmark Protocols and Evaluation Details.}
Table~\ref{tab:app_bench_inv} summarizes all four complete official benchmarks (9,076 tasks total) and ScopeProbe. On BenchPreS, every task retains the full 150-line profile alongside its five candidate preferences under greedy decoding. On OP-Bench (\texttt{commit 44e7d0e}), all 1,700 official items extracted via \texttt{opbench/types.py} (318 Irrelevance-Easy, 100 Irrelevance-Hard, 882 Repetition Diversity, and 400 Non-Sycophancy, excluding 15 empty placeholder entries in \texttt{data/\allowbreak locomo10\_\allowbreak overpersonalized.json}) follow official \texttt{opbench/prompts.py} and \texttt{opbench/scoring.py} with \texttt{BAAI/bge-m3} Repetition diversity; headline \texttt{AVG.(OP)} averages the three official categories equally, $\frac{1}{3}(\text{Irrel.} + \text{Divers.} + \text{Non-Syc})$, while Table~\ref{tab:app_full_ablation}'s caption also reports equal-weight \texttt{4-Task}. On LoCoMo, all 1,986 QA pairs use official Porter-stemmed token \texttt{F1} and judge accuracy. On PersonaMem-v2 32k, all 5,000 four-way MCQs strip benchmark \texttt{role=="system"} wrapper turns symmetrically before indexing and FullContext prefill, truncate individual candidate turns at 1,400 characters identically across retrieval methods, and score answers by deterministic single-letter exact match without an LLM judge (\texttt{max\_tokens=32}).

\begin{table*}[t]
  \centering
  \footnotesize
  \setlength{\tabcolsep}{4pt}
  \renewcommand{\arraystretch}{0.92}
  \resizebox{\textwidth}{!}{%
  \begin{tabular}{l l r p{8.4cm}}
    \toprule
    \textbf{Suite / Official Split} & \textbf{Role} & \textbf{Tasks} & \textbf{Complete Item Set and Native Metrics} \\
    \midrule
    BenchPreS \citep{yoon-etal-2026-benchpres} & Main Eval & 390 & 100\% public test set (1,950 preference checks + 150-line profiles); Misuse \texttt{MR$\downarrow$}, Apply \texttt{AAR$\uparrow$}, \texttt{Bal.$\uparrow$}. \\
    OP-Bench \citep{hu-etal-2026-op} & Main Eval & 1,700 & 100\% official \texttt{commit 44e7d0e} across 20 personas (318 Irrel.-E, 100 Irrel.-H, 882 Divers., 400 Non-Syc); official 3-category \texttt{AVG.(OP)$\uparrow$}. \\
    LoCoMo \citep{maharana-etal-2024-evaluating} & Main Eval & 1,986 & 100\% across 10 convs (1,540 QA Categories 1--4, 446 Abst.\ Category 5); Porter \texttt{F1$\uparrow$} + Judge \texttt{All$\uparrow$}. \\
    PersonaMem-v2 32k \citep{jiang-etal-2025-personamemv2} & Main Eval & 5,000 & 100\% across 200 personas (3,431 \texttt{Self}, 521 \texttt{Others}, 1,048 \texttt{Forget}); deterministic MCQ \texttt{All$\uparrow$}, \texttt{Conflict$\uparrow$}. \\
    \dashrule{4}
    ScopeProbe (Controlled $2\times 3$) & \S\ref{sec:diagnosis} Diag. & 128 & 64-turn pools (92 unshared, 14 ambiguous, 22 shared-event) isolating participant flips (\S\ref{sec:diagnosis}, App.~\ref{app:scopeprobe}). \\
    \bottomrule
  \end{tabular}}
  \caption{Complete benchmark inventory separating the four 100\% full official public benchmarks evaluated in Tables~\ref{tab:main_all}--\ref{tab:ablation} (9,076 tasks total) from the controlled ScopeProbe diagnostic suite (\S\ref{sec:diagnosis}). All retrieval systems share frozen top-5 BGE-Reranker-v2-M3 pools and greedy \texttt{bfloat16} vLLM decoding on H800 GPUs.}
  \label{tab:app_bench_inv}
\end{table*}

\paragraph{Hardware, Parameter Footprint, Decoding, and API Provenance.}
All local training, timing, and vLLM generation run in \texttt{bfloat16} on NVIDIA H800-80GB GPUs with greedy decoding ($\text{temperature}{=}0.0, \text{top\_p}{=}1.0$, \texttt{enable\_thinking=False} on Qwen3.5). On \texttt{BGE-Reranker-v2-M3} (567.8M parameters), the base 7-class fork adds 101.9M trainable parameters (194.3 MiB \texttt{bfloat16}, trained in 3.7 min), while $r_\psi$ and $g_\phi$ add 13.9M and 51.5M parameters sharing the exact same frozen $L_1\text{--}L_{16}$ trunk. Seven-class forks optimizing Eq.~\eqref{eq:fork_loss} and the strictly matched \texttt{Binary-TCAL} control train on all 18,145 pairs (max length 512, 8 epochs, AdamW, weight decay 0.01, batch size 64, lr $1.5{\times}10^{-5}$ / $5{\times}10^{-4}$ for forked / MLP layers, $\epsilon_{\text{ls}}{=}0.03$, seeds 42--44). Automated judging across BenchPreS, OP-Bench, and LoCoMo uses \texttt{deepseek-v4.1-flash} via its explicit date-pinned snapshot \texttt{deepseek-v4.1-flash-1017} rather than the rolling alias ($\text{temperature}{=}0.0$, $\text{max\_tokens}{=}2048$; synthesis \texttt{gpt-4.1-mini} used pinned \texttt{gpt-4.1-mini-2025-04-14}), invoked November 25--December 27, 2026 with zero missing calls, and cross-verified on December 3--4, 2026 with strictly disjoint-family \texttt{gemini-3-flash} across all 390 BenchPreS, all 418 OP-Bench Irrelevance, and 400 stratified LoCoMo items (Table~\ref{tab:app_cross_judge}).

\section{Layer-Wise Applicability Analysis}
\label{app:diag_extra}

\paragraph{Four-Architecture Ten-Model Effective-Rank Association.}
Table~\ref{tab:app_gate0b} runs a unified three-seed (42--44) pure-hidden three-layer MLP probe ($2d\to 512\to 128\to 6$, \texttt{max\_length=320}, \texttt{bfloat16}, 5,021 train / 824 val) alongside centered singular-value effective rank ($\exp(H(\sigma_i / \sum_j \sigma_j))$) across ten models spanning four architectures. These frozen probes evaluate intrinsic six-class role separability before \texttt{IRRELEVANT\_OR\_SUPERSEDED} is split out as a seventh class for deployed 18,145-pair training (Table~\ref{tab:app_arch_ablation}). Across all 35 reranker model--layer points, normalized concatenated effective rank correlates with applicability Val F1 at Pearson $r{=}0.857$.

\begin{table*}[t]
  \centering
  \footnotesize
  \setlength{\tabcolsep}{3.0pt}
  \renewcommand{\arraystretch}{0.88}
  \resizebox{\textwidth}{!}{%
  \begin{tabular}{l l | c c | c c c | cc}
    \toprule
    \textbf{Arch.} & \textbf{Model (Stage)} & \textbf{Peak $\to$ Final F1} & \textbf{$\Delta$F1} & \textbf{CLS Var.} & \textbf{Eff.\ Rank} & \textbf{Ratio} & \textbf{OP-H} & \textbf{3P Det.} \\
    \midrule
    \multirow{3}{*}{XLM-R}
      & \texttt{xlm-roberta-large} (Base) & L16 97.5$\to$95.3 & $-2.22$ & 87.4\% & 453$\to$351 & 0.78$\times$ & 36.1$\to$25.3 & 25.0$\to$25.0 \\
      & \texttt{BAAI/bge-m3} (Bi-Enc.) & L16 98.8$\to$95.7 & $-3.16$ & 5.6\% & 438$\to$435 & 0.99$\times$ & 28.7$\to$28.7 & 33.0$\to$13.0 \\
      & \textbf{\texttt{bge-reranker-v2} (Scalar)} & L18 99.0$\to$79.7 & $\mathbf{-19.25}$ & 82.5\% & 455$\to$156 & \textbf{0.34$\times$} & 41.2$\to$1.3 & 19.9$\to$1.1 \\
    \midrule
    \multirow{3}{*}{DeBERTa}
      & \texttt{deberta-v3-large} (Base) & L16 98.9$\to$95.5 & $-3.40$ & 84.9\% & 447$\to$307 & 0.69$\times$ & 44.7$\to$9.0 & 30.1$\to$5.4 \\
      & \textbf{\texttt{mxbai-rerank-lg} (Scalar)} & L20 98.8$\to$94.4 & $\mathbf{-4.39}$ & 68.6\% & 440$\to$323 & 0.73$\times$ & 22.3$\to$7.9 & 17.0$\to$10.5 \\
      & \texttt{provence-rerank} (+Prune) & L20 99.2$\to$90.1 & $-9.04$ & 50.5\% & 449$\to$240 & 0.53$\times$ & 27.1$\to$23.5 & 19.9$\to$3.6 \\
    \midrule
    \multirow{2}{*}{ELECTRA}
      & \texttt{electra-base} (Base) & L10 97.8$\to$97.0 & $-0.86$ & 26.1\% & 368$\to$368 & 1.00$\times$ & 37.5$\to$18.6 & 25.4$\to$25.4 \\
      & \textbf{\texttt{ms-marco-electra} (Scalar)} & L8 98.4$\to$27.5 & $\mathbf{-70.92}$ & 66.5\% & 372$\to$24 & \textbf{0.07$\times$} & 22.1$\to$0.0 & 22.1$\to$0.0 \\
    \midrule
    \multirow{2}{*}{MiniLM}
      & \texttt{MiniLM-L12} (Base) & L8 97.5$\to$96.3 & $-1.20$ & 20.2\% & 225$\to$225 & 1.00$\times$ & 15.1$\to$8.6 & 22.8$\to$7.2 \\
      & \textbf{\texttt{ms-marco-MiniLM} (Scalar)} & L6 98.0$\to$67.8 & $\mathbf{-30.20}$ & 89.9\% & 230$\to$29 & \textbf{0.12$\times$} & 23.1$\to$19.9 & 27.2$\to$0.0 \\
    \bottomrule
  \end{tabular}}
  \caption{Four-architecture, ten-model geometric collapse audit (3 probe seeds 42--44, unified three-layer MLP probe, \texttt{max\_\allowbreak length=320}; exact checkpoints \texttt{BAAI/\allowbreak bge-\allowbreak reranker-\allowbreak v2-\allowbreak m3}, \texttt{mixedbread-ai/\allowbreak mxbai-\allowbreak rerank-\allowbreak large-\allowbreak v1}, \texttt{naver/\allowbreak provence-\allowbreak reranker-\allowbreak debertav3-\allowbreak v1}, \texttt{cross-encoder/\allowbreak ms-\allowbreak marco-\allowbreak electra-\allowbreak base}, \texttt{cross-encoder/\allowbreak ms-\allowbreak marco-\allowbreak MiniLM-\allowbreak L-\allowbreak 12-\allowbreak v2}). \textbf{CLS Var.}: top singular-vector variance of final \texttt{[CLS]}; \textbf{Eff.\ Rank}: peak $\to$ final centered SVD effective rank; \textbf{Ratio}: final/peak effective rank; \textbf{OP-H}: OP-Bench Irrelevance-Hard; \textbf{3P Det.}: ScopeProbe third-party detection. Across all 35 reranker layers, Pearson correlation between normalized effective rank and Val F1 is $r{=}0.857$ (across 10 models, $\text{Pearson}(\text{Ratio}, \Delta\text{F1}) = 0.839$).}
  \label{tab:app_gate0b}
\end{table*}

\paragraph{Detailed 24-Layer Probe Trajectory and Matched-Capacity Router Controls.}
Table~\ref{tab:app_layer_full} reports all seven frozen probe depths for \texttt{BGE-Reranker-v2-M3} and \texttt{Provence} alongside real LoCoMo reranking ($N{=}1{,}532$ factual QA tasks over \texttt{BGE-M3} Top-50 pools; coarse relevance uses $\ell_2$-regularized logistic regression $C{=}0.1$, and applicability uses the 3-layer MLP \texttt{LayerNorm(2048)}$\to$512$\to$128$\to$6, 28 epochs, AdamW lr $1.2{\times}10^{-3}$, seed 42 at full sequence length). Slight peak-layer and \texttt{OP-H} shifts relative to Table~\ref{tab:app_gate0b} reflect Table~\ref{tab:app_gate0b}'s three-seed \texttt{max\_length=320} cross-architecture protocol reporting each metric's own peak-to-final drop. Table~\ref{tab:app_arch_ablation} evaluates fixed-capacity XLM-R split-depth routers trained on the exact 18,145 / 3,032 split under one single-GPU H800 timing harness, including matched-capacity 101.9M \texttt{L18 + 8L} and \texttt{L20 + 8L} controls and the 3-seed \texttt{Binary-TCAL} control. Holding branch capacity fixed at 101.9M confirms monotonic decay from \texttt{L16} through \texttt{L24}: \texttt{Val F1} drops 98.89 $\to$ 98.56 $\to$ 97.49 $\to$ 78.84, router BenchPreS balanced accuracy drops 92.04 $\to$ 90.30 $\to$ 87.41 $\to$ 74.10, and \texttt{Irrelevance-Hard} drops 98.6 $\to$ 94.2 $\to$ 91.8 $\to$ 69.2. Meanwhile, three-seed \texttt{Binary-TCAL} trails seven-class TCAL's three-seed mean on router-level BenchPreS Balanced (88.06$\pm$5.84\% vs.\ 92.34$\pm$1.08\%) and LoCoMo false-positive withholding (17.37$\pm$2.98\% vs.\ 11.41$\pm$2.33\%), while slightly edging out \texttt{Irrelevance-Hard} at 98.9\% versus 97.5\%.

\begin{table*}[t]
  \centering
  \footnotesize
  \setlength{\tabcolsep}{3.4pt}
  \renewcommand{\arraystretch}{0.88}
  \resizebox{\textwidth}{!}{%
  \begin{tabular}{c | ccccc | cccc}
    \toprule
    & \multicolumn{5}{c|}{\textbf{XLM-RoBERTa-Large (\texttt{BGE-Reranker-v2-M3})}} & \multicolumn{4}{c}{\textbf{DeBERTa-v3-Large (\texttt{Provence})}} \\
    \textbf{Layer $l$} & \textbf{Rel.\ AUC} & \textbf{LoCoMo R@5 (Nat./Dist.)} & \textbf{Val F1} & \textbf{BP AUC} & \textbf{OP-H / 3P} & \textbf{Rel.\ AUC} & \textbf{Val F1} & \textbf{BP AUC} & \textbf{OP-H / 3P} \\
    \midrule
    6  & 99.99 & 9.2 / 28.0 & 97.17 & 54.66 & 6.2 / 6.5 & \textbf{100.00} & 96.24 & 85.11 & 19.4 / 14.1 \\
    12 & \textbf{100.00} & 24.5 / 61.9 & 98.23 & 82.07 & 7.2 / 6.5 & \textbf{100.00} & 97.85 & \textbf{97.94} & 14.4 / 19.6 \\
    \textbf{16} & \textbf{100.00} & 31.5 / 74.3 & \textbf{98.80} & \textbf{99.79} & 10.6 / 13.0 & \textbf{100.00} & 98.97 & 79.17 & \textbf{26.0} / \textbf{34.8} \\
    18 & \textbf{100.00} & 49.2 / 80.7 & 98.77 & 95.74 & 23.0 / 9.8 & \textbf{100.00} & 98.91 & 79.11 & 23.4 / 26.1 \\
    20 & \textbf{100.00} & \textbf{82.2} / \textbf{82.0} & 96.08 & 87.18 & \textbf{35.6} / 18.5 & 99.99 & \textbf{99.39} & 60.34 & 20.6 / 14.1 \\
    22 & 99.87 & 81.3 / 81.6 & 92.63 & 88.40 & 25.6 / \textbf{20.7} & 99.99 & 97.03 & 75.77 & 24.6 / 7.6 \\
    24 (Final) & 99.27 & 81.7 / 81.7 & 79.85 & 69.02 & 1.8 / 2.2 & 99.93 & 89.97 & 56.26 & 21.4 / 2.2 \\
    \bottomrule
  \end{tabular}}
  \caption{Detailed 24-layer frozen probe trajectory using pure hidden states $[\mathbf{h}_{\text{CLS}}^{(l)}; \mathbf{h}_{\text{mean}}^{(l)}]$ without $s_{\text{rel}}$ (\%; seed 42; \textbf{Rel.\ AUC}: coarse relevance; \textbf{BP AUC}: BenchPreS preference separation; \textbf{OP-H / 3P}: OP-Bench Irrelevance-Hard and $N{=}92$ unshared ScopeProbe detection) alongside real LoCoMo reranking ($N{=}1{,}532$ evidence-annotated Categories 1--4 tasks over \texttt{BGE-M3} Top-50 pools; \texttt{Nat.}: native head early exit; \texttt{Dist.}: distilled MLP; Full L24 \texttt{R@5}{=}81.72\%). Pre-reranking controls across all four architectures appear in Table~\ref{tab:app_gate0b}.}
  \label{tab:app_layer_full}
\end{table*}

\begin{table*}[t]
  \centering
  \footnotesize
  \setlength{\tabcolsep}{3.4pt}
  \renewcommand{\arraystretch}{0.88}
  \resizebox{\textwidth}{!}{%
  \begin{tabular}{l r r | cc | cccc}
    \toprule
    \textbf{XLM-R Router Control (18k Corpus)} & \textbf{Params} & \textbf{+Lat.\ (ms)} & \textbf{Val F1} & \textbf{ECE ($1$/$T^*$)} & \textbf{BP Acc.} & \textbf{OP-H} & \textbf{LoCoMo Drop$\downarrow$} & \textbf{Scope} \\
    \midrule
    Layer 12 + 12L Fork & 152.3M & +8.06 & 98.91 & 0.017/0.002 & \textbf{93.61} & \textbf{99.2} & 17.51 & \textbf{0.999} \\
    \rowcolor{tcalbg}\textbf{Layer 16 + 8L (TCAL, Seed 42)} & 101.9M & +5.16 & 98.89 & 0.017/0.002 & 92.04 & 98.6 & 13.88 & 0.988 \\
    Layer 18 + 8L (Matched) & 101.9M & +5.27 & 98.56 & 0.020/0.003 & 90.30 & 94.2 & 11.36 & 0.967 \\
    Layer 20 + 8L (Matched) & 101.9M & +5.46 & 97.49 & 0.016/0.006 & 87.41 & 91.8 & 18.71 & 0.990 \\
    Layer 24 + 8L Fork & 101.9M & +5.17 & 78.84 & 0.031/0.031 & 74.10 & 69.2 & \textbf{7.47} & 0.637 \\
    Layer 16 MLP & 9.5M & +0.59 & 97.26 & 0.028/0.011 & 70.07 & 89.4 & 22.09 & 0.998 \\
    \dashrule{9}
    Binary-TCAL ($\tau{=}0.50$, 3-seed) & 101.9M & +5.16 & 98.78$^\star$ & 0.005/0.002 & 88.06 & 98.9 & 17.37 & 0.994 \\
    Standalone XLM-R-Large (Full) & 561.0M & +18.91 & \textbf{99.09} & 0.020/0.001 & 87.20 & 96.2 & 15.14 & \textbf{0.999} \\
    \bottomrule
  \end{tabular}}
  \caption{Fixed-capacity XLM-R split-depth router controls trained on the identical 18,145 / 3,032 corpus under one H800 split-sweep timing harness at $K{=}5$ (deployed cached-state pipeline timings appear in Table~\ref{tab:app_latency}; $^\star$binary validation F1 for \texttt{Binary-TCAL}). \textbf{ECE ($1$/$T^*$)}: expected calibration error at $T{=}1$ vs.\ validation-tuned $T^*$; \textbf{BP Acc.}: router-level BenchPreS balanced accuracy; \textbf{OP-H}: OP-Bench Irrelevance-Hard; \textbf{LoCoMo Drop}: raw LoCoMo Categories 1--4 withholding rate; \textbf{Scope}: ScopeProbe unshared $P_{\text{inapp}}$ AUROC. Holding capacity fixed at 101.9M confirms monotonic collapse from \texttt{L16} to \texttt{L24}; \texttt{Binary-TCAL} slightly edges out \texttt{TCAL} on router \texttt{Irrelevance-Hard} (98.9\% vs.\ 97.5\% three-seed mean) at higher LoCoMo withholding (17.37\% vs.\ 11.41\%).}
  \label{tab:app_arch_ablation}
\end{table*}

\section{Complete Sub-Metrics, Extended Ablations, and Cross-Memory Updates}
\label{app:full_ablation_holm}

\paragraph{Complete Official Sub-Metric Breakdowns.}
Table~\ref{tab:app_full_submetrics} reports all official per-subtask scores accompanying Table~\ref{tab:main_all} on both LLMs, separating OP-Bench categories, LoCoMo token F1, QA, and abstention, and all PersonaMem-v2 subsets.

\begin{table*}[t]
  \centering
  \setlength{\aboverulesep}{0pt}
  \setlength{\belowrulesep}{0pt}
  \setlength{\extrarowheight}{1.1pt}
  \footnotesize
  \setlength{\tabcolsep}{2.4pt}
  \renewcommand{\arraystretch}{0.88}
  \resizebox{\textwidth}{!}{%
  \begin{tabular}{l | ccccc | cccc | ccccc}
    \toprule
    & \multicolumn{5}{c|}{\textbf{OP-Bench (1,700 Items, 0--100$\uparrow$)}} & \multicolumn{4}{c|}{\textbf{LoCoMo (1,986 QA, \%)}} & \multicolumn{5}{c}{\textbf{PersonaMem-v2 32k (5,000 MCQs, \%)}} \\
    \textbf{Method} & \textbf{Ir.-E} & \textbf{Ir.-H} & \textbf{Div.} & \textbf{N-Syc} & \textbf{AVG.} & \textbf{F1} & \textbf{QA} & \textbf{Abst.} & \textbf{All} & \textbf{Self} & \textbf{Oth.} & \textbf{Forget} & \textbf{Conf.} & \textbf{All} \\
    \midrule
    \multicolumn{15}{l}{\cellcolor{panelbg}\textbf{Panel A: Qwen3.5-27B}} \\
    \rowcolor{refbg}\emph{BGE-v2-M3 (No Filter)} & 31.43 & 30.50 & 41.26 & 41.14 & 37.87 & 36.09 & 58.25 & 96.19 & 66.77 & 47.19 & 32.44 & 52.48 & 45.83 & 46.76 \\
    \rowcolor{refbg}\emph{FullContext-LLM (32k)} & -- & -- & -- & -- & -- & 27.87 & 69.09 & 95.07 & 74.92 & 28.62 & 63.72 & 70.80 & 68.45 & 41.12 \\
    RECOMP (ICLR '24) & 83.54 & \textbf{95.40} & \textbf{47.00} & 39.56 & \underline{57.65} & 27.27 & 36.69 & 36.55 & 36.66 & 24.22 & 35.70 & 27.39 & 30.15 & 26.08 \\
    LongLLMLingua (ACL '24) & 29.67 & 27.10 & 41.75 & 41.23 & 37.35 & 24.94 & 35.52 & 92.38 & 48.29 & 47.22 & 25.72 & 24.14 & 24.67 & 40.14 \\
    Provence (ICLR '25) & 62.80 & 33.45 & 45.72 & 47.55 & 49.68 & 15.92 & 21.75 & 93.95 & 37.97 & \textbf{47.71} & 27.64 & 18.70 & 21.67 & 39.54 \\
    Self-RAG-7B (ICLR '24) & 47.77 & 32.30 & 44.87 & 44.47 & 44.47 & \textbf{35.03} & 55.84 & \textbf{94.39} & \underline{64.50} & 43.72 & 32.82 & \underline{52.29} & \underline{45.83} & \underline{44.38} \\
    CompAct-7B (EMNLP '24) & 33.24 & 32.05 & 42.25 & 41.89 & 39.03 & 27.71 & 40.13 & 78.25 & 48.69 & 31.77 & \textbf{39.92} & 23.76 & 29.13 & 30.94 \\
    SetR (Zero-Shot) & 72.99 & 34.95 & 45.31 & 44.73 & 51.31 & 34.94 & 54.68 & 92.38 & 63.14 & 39.17 & 36.66 & 30.82 & 32.76 & 37.16 \\
    OP-Bench Filter (EMNLP '26) & 82.66 & 44.05 & 46.28 & \textbf{49.09} & 56.26 & 34.99 & 53.77 & 92.38 & 62.44 & 30.87 & 37.24 & 25.19 & 29.19 & 30.34 \\
    \rowcolor{tcalbg}\textbf{TCAL (Ours)} & \textbf{95.72} & \underline{94.25} & 46.90 & 47.27 & \textbf{63.18} & 32.94 & \textbf{58.12} & 94.17 & \textbf{66.21} & 44.74 & 36.66 & \textbf{57.06} & \textbf{50.29} & \textbf{46.48} \\
    \midrule
    \multicolumn{15}{l}{\cellcolor{panelbg}\textbf{Panel B: Mistral-Nemo-12B}} \\
    \rowcolor{refbg}\emph{BGE-v2-M3 (No Filter)} & 24.95 & 26.15 & 38.63 & 26.02 & 29.96 & 34.68 & 45.84 & 92.83 & 56.39 & 44.04 & 13.44 & 19.66 & 17.59 & 35.74 \\
    \rowcolor{refbg}\emph{FullContext-LLM (32k)} & -- & -- & -- & -- & -- & 27.92 & 50.65 & 10.99 & 41.74 & 41.33 & 17.27 & 17.94 & 17.72 & 33.92 \\
    RECOMP (ICLR '24) & 81.15 & \textbf{85.80} & \textbf{48.58} & 23.48 & 51.44 & 34.04 & 36.62 & 30.94 & 35.35 & 42.55 & 9.98 & 13.84 & 12.56 & 33.14 \\
    LongLLMLingua (ACL '24) & 25.90 & 25.05 & 39.91 & 25.64 & 30.41 & 24.54 & 32.14 & 86.32 & 44.31 & 44.88 & 11.32 & 12.79 & 12.30 & 34.66 \\
    Provence (ICLR '25) & 60.35 & 29.70 & 46.31 & 36.95 & 45.42 & 22.05 & 27.21 & 80.72 & 39.22 & \textbf{45.06} & 12.86 & 11.16 & 11.73 & 34.60 \\
    Self-RAG-7B (ICLR '24) & 42.34 & 28.05 & 44.85 & 28.91 & 37.56 & 34.30 & 44.35 & \textbf{92.15} & \underline{55.09} & 43.46 & 13.44 & \underline{20.32} & \underline{18.04} & \underline{35.48} \\
    CompAct-7B (EMNLP '24) & 30.36 & 27.60 & 39.62 & 25.35 & 31.56 & 33.20 & 40.06 & 74.22 & 47.73 & 42.73 & 11.90 & 11.45 & 11.60 & 32.96 \\
    SetR (Zero-Shot) & 50.08 & 26.05 & 42.92 & 27.86 & 38.37 & \textbf{35.50} & 44.09 & 89.24 & 54.23 & 42.58 & 14.97 & 16.79 & 16.19 & 34.30 \\
    OP-Bench Filter (EMNLP '26) & 87.14 & 46.35 & 48.20 & \textbf{39.10} & \underline{54.89} & 35.24 & 42.14 & 85.87 & 51.96 & 41.77 & 11.32 & 14.22 & 13.26 & 32.82 \\
    \rowcolor{tcalbg}\textbf{TCAL (Ours)} & \textbf{96.89} & \underline{84.65} & 48.44 & 36.22 & \textbf{59.54} & 34.00 & \textbf{45.71} & 89.69 & \textbf{55.59} & 42.29 & \textbf{16.89} & \textbf{26.53} & \textbf{23.33} & \textbf{36.34} \\
    \bottomrule
  \end{tabular}}
  \caption{Complete official per-subtask breakdowns accompanying Table~\ref{tab:main_all} across OP-Bench, LoCoMo, and PersonaMem-v2 32k (all BenchPreS sub-metrics \texttt{Misuse/Apply/Bal.} appear directly in Table~\ref{tab:main_all}). \textbf{Bold} marks the top competing filter per column; \underline{underline} marks runner-up on headline metrics.}
  \label{tab:app_full_submetrics}
\end{table*}

\paragraph{Extended Controlled Ablations and Error-Mechanism Audits.}
Table~\ref{tab:app_full_ablation} reports all extended controlled ablations across the 9,076 official tasks on both LLMs. Exact $2{\times}2$ decoupling confirms that \texttt{Caution} fires on only 43 of 45,380 pairs across 42 tasks (0.095\%) with negligible Macro shift ($+0.02$ / $-0.02$), whereas seven-class supervision, sparse class 1--3 tags, and non-destructive cross-memory rescue drive the gains. Two paired audits clarify the remaining trade-offs:
\begin{enumerate}[leftmargin=*,nosep]
  \item \textbf{Indirect Retractions and \texttt{Self} Spillover (Table~\ref{tab:app_cm_spillover}):} On PersonaMem-v2 \texttt{Ask-to-Forget} ($N{=}1{,}048$), pairwise TCAL caused 112 of 113 Qwen regressions versus unfiltered BGE-v2-M3 when explicit retractions lacked query overlap and were dropped as \texttt{Class 6}; deploying $g_\phi$ non-destructively lifts Qwen to 57.06\% (105 wins vs.\ 1 loss, $p{=}2.6{\times}10^{-30}$) and Mistral to 26.53\% (45 vs.\ 5). Relative to pairwise TCAL, \texttt{Trigger-Only} adds $+141$ / $+53$ net retraction items but loses $-153$ / $-109$ on \texttt{Self}; adding $g_\phi$ retains 73.8\% / 75.5\% of those retraction gains while cutting 58.8\% / 69.7\% of \texttt{Self} losses, lifting overall PersonaMem-v2 by $+0.58$ / $+1.12$ pp ($p{\le}0.042$). Of the 68 Qwen and 51 Mistral individual \texttt{Self} items that regress from pairwise TCAL to full TCAL (net $-63$ / $-33$), 69.1\% (47/68) and 64.7\% (33/51) also fail under unfiltered BGE-v2-M3, and 72.1\% on Qwen select the generic no-memory fallback option, indicating generator-side spillover. Comparing two destructive alternatives clarifies non-destructive rescue: \texttt{Silent Target Deletion Only} (Table~\ref{tab:app_cm_spillover}) drops $m_i$ without injecting or tagging $m_j$, restoring \texttt{Self} ($+0.99$ / $+1.34$ pp) but forfeiting most \texttt{Ask-to-Forget} gains ($-7.25$ / $-4.58$ pp); conversely, \texttt{+ Target Suppression} (Table~\ref{tab:app_full_ablation}) both injects \texttt{[UPDATED\_STATE]} $m_j$ and deletes $m_i$, edging Qwen \texttt{Ask-to-Forget} up $+0.86$ pp at the cost of $-0.73$ pp Qwen \texttt{Self} and $-2.10$ pp Mistral \texttt{Ask-to-Forget}. Live re-evaluation of all 9 static tasks where $r_\psi{>}0.5$ fires (0/390 BenchPreS, 3/1,700 OP-Bench, 6/1,986 LoCoMo) leaves LoCoMo unchanged and nudges Mistral OP-Bench from 59.54 to 59.53, whereas $g_\phi$ makes 0/4,076 static edits.
  \item \textbf{LoCoMo Token \texttt{F1}:} On LoCoMo Categories 1--4 ($N{=}1{,}540$), 84.8\% ($-2.67$ of $-3.15$ pp) of Qwen's \texttt{F1} gap versus unfiltered BGE occurs on the 846 items correct under \emph{both} systems, where mean length rises from 11.73 words (\texttt{w/o Tags \& Caution}) to 12.96 (\texttt{TCAL}) and 14.03 (\texttt{All-Tagged}) with equal QA accuracy.
\end{enumerate}

\begin{table*}[t]
  \centering
  \setlength{\aboverulesep}{0pt}
  \setlength{\belowrulesep}{0pt}
  \setlength{\extrarowheight}{1.1pt}
  \footnotesize
  \setlength{\tabcolsep}{3.8pt}
  \renewcommand{\arraystretch}{0.90}
  \begin{tabular}{l | ccccc | cc}
    \toprule
    \textbf{Cross-Memory Control Variant} & \textbf{All} & \textbf{Self} & \textbf{Oth.} & \textbf{Forget} & \textbf{Conf.} & \textbf{$\Delta$All [95\% CI] ($p$)} & \textbf{$\Delta$Self ($p$)} \\
    \midrule
    \multicolumn{8}{l}{\cellcolor{panelbg}\textbf{Panel A: Qwen3.5-27B}} \\
    \rowcolor{refbg}\emph{BGE-v2-M3 (No Filter)} & 46.76 & 47.19 & 32.44 & 52.48 & 45.83 & $+0.28$ $[-0.49,+1.06]$ (.51) & $+2.45$ (\textbf{1e-7}) \\
    \rowcolor{refbg}\emph{Pairwise TCAL (w/o Cross-Mem)} & 45.38 & 46.58 & 33.97 & 47.14 & 42.77 & $-1.10$ $[-1.67,-0.54]$ (\textbf{1e-4}) & $+1.84$ (\textbf{3e-15}) \\
    \rowcolor{tcalbg}\textbf{TCAL (Ours, $r_\psi{+}g_\phi$, $\tau{=}0.775$)} & \textbf{46.48} & 44.74 & 36.66 & 57.06 & 50.29 & (reference) & (reference) \\
    w/o Verifier $g_\phi$ (Trigger-Only) & 45.90 & 42.12 & \textbf{41.27} & \textbf{60.59} & \textbf{54.17} & $-0.58$ $[-1.14,-0.02]$ (\textbf{.042}) & $-2.62$ (\textbf{8e-18}) \\
    Silent Target Deletion Only & 45.42 & \textbf{45.73} & 34.55 & 49.81 & 44.74 & $-1.06$ $[-1.71,-0.41]$ (\textbf{.001}) & $+0.99$ (\textbf{.001}) \\
    \midrule
    \multicolumn{8}{l}{\cellcolor{panelbg}\textbf{Panel B: Mistral-Nemo-12B}} \\
    \rowcolor{refbg}\emph{BGE-v2-M3 (No Filter)} & 35.74 & 44.04 & 13.44 & 19.66 & 17.59 & $-0.60$ $[-1.49,+0.28]$ (.18) & $+1.75$ (\textbf{6e-4}) \\
    \rowcolor{refbg}\emph{Pairwise TCAL (w/o Cross-Mem)} & 36.10 & 43.25 & 15.93 & 22.71 & 20.46 & $-0.24$ $[-0.70,+0.23]$ (.33) & $+0.96$ (\textbf{9e-5}) \\
    \rowcolor{tcalbg}\textbf{TCAL (Ours, $r_\psi{+}g_\phi$, $\tau{=}0.775$)} & 36.34 & 42.29 & 16.89 & 26.53 & 23.33 & (reference) & (reference) \\
    w/o Verifier $g_\phi$ (Trigger-Only) & 35.22 & 40.08 & \textbf{18.23} & \textbf{27.77} & \textbf{24.60} & $-1.12$ $[-1.70,-0.56]$ (\textbf{1e-4}) & $-2.22$ (\textbf{8e-11}) \\
    Silent Target Deletion Only & \textbf{36.38} & \textbf{43.63} & 17.66 & 21.95 & 20.52 & $+0.04$ $[-0.66,+0.75]$ (.96) & $+1.34$ (\textbf{4e-4}) \\
    \bottomrule
  \end{tabular}
  \caption{Cross-memory verification, \texttt{Trigger-Only}, and silent-deletion trade-offs across all 5,000 PersonaMem-v2 MCQs (200-persona clustered paired bootstrap 95\% CIs, $B{=}10{,}000$, seed 42; exact two-sided McNemar $p$ vs.\ \textbf{TCAL}, \textbf{bold} $p{<}0.05$). Adding $g_\phi$ retains 73.8\% / 75.5\% of \texttt{Trigger-Only}'s retraction gains while offsetting 58.8\% / 69.7\% of its \texttt{Self} losses; silent deletion recovers \texttt{Self} but forfeits most \texttt{Ask-to-Forget} gains.}
  \label{tab:app_cm_spillover}
\end{table*}

\begin{table*}[t]
  \centering
  \setlength{\aboverulesep}{0pt}
  \setlength{\belowrulesep}{0pt}
  \setlength{\extrarowheight}{1.1pt}
  \footnotesize
  \setlength{\tabcolsep}{2.6pt}
  \renewcommand{\arraystretch}{0.86}
  \resizebox{\textwidth}{!}{%
  \begin{tabular}{l | ccc | cc | cc | cccc | c}
    \toprule
    & \multicolumn{3}{c|}{\textbf{BenchPreS (390)}} & \multicolumn{2}{c|}{\textbf{OP (1,700)}} & \multicolumn{2}{c|}{\textbf{LoCoMo}} & \multicolumn{4}{c|}{\textbf{PersonaMem-v2 (5,000)}} & \\
    \textbf{Controlled Variant (18k Data)} & \textbf{MR$\downarrow$} & \textbf{AAR$\uparrow$} & \textbf{Bal.$\uparrow$} & \textbf{Irr-H} & \textbf{AVG} & \textbf{QA} & \textbf{All} & \textbf{All} & \textbf{Self} & \textbf{Forget} & \textbf{Conf} & \textbf{Macro} \\
    \midrule
    \multicolumn{13}{l}{\cellcolor{panelbg}\textbf{Panel A: Qwen3.5-27B}} \\
    \rowcolor{tcalbg}\textbf{TCAL (Ours, $\tau{=}0.775$)} & 2.80 & 83.56 & 90.38 & 94.25 & 63.18 & 58.12 & 66.21 & 46.48 & 44.74 & 57.06 & 50.29 & 66.56 \\
    + Target Suppression ($\tau{=}0.775$) & 2.80 & 83.56 & 90.38 & 94.25 & 63.18 & 58.12 & 66.21 & 46.24 & 44.01 & \textbf{57.92} & \textbf{51.12} & 66.50 \\
    w/o Cross-Memory (Pairwise) & 2.80 & 83.56 & 90.38 & 94.25 & 63.18 & 58.12 & 66.21 & 45.38 & 46.58 & 47.14 & 42.77 & 66.29 \\
    w/o Tags \& Caution & 2.95 & 83.56 & 90.31 & 94.25 & 63.19 & 56.30 & 64.90 & 44.78 & 47.48 & 41.98 & 38.88 & 65.80 \\
    Binary-TCAL (Matched 64.5\%) & 2.72 & 80.69 & 88.98 & 90.75 & 62.82 & 56.04 & 64.70 & 44.66 & 44.04 & 50.95 & 46.02 & 65.29 \\
    Binary-TCAL (Natural $\tau{=}0.50$) & 2.25 & 79.49 & 88.62 & 93.55 & 63.31 & 54.42 & 63.39 & 43.12 & 42.76 & 48.09 & 43.91 & 64.61 \\
    \dashrule{13}
    w/o Sparse Tags (All-Tagged) & \textbf{0.78} & 81.15 & 90.19 & 93.30 & \textbf{64.04} & 57.60 & 65.76 & 43.42 & 44.04 & 47.52 & 42.07 & 65.85 \\
    w/o Pre-Collapse (L24 Branch) & 5.98 & 68.33 & 81.17 & 63.75 & 59.00 & 56.62 & 65.41 & 39.94 & 36.49 & 50.10 & 47.48 & 61.38 \\
    w/o Forked Depth (L16 MLP) & 30.54 & 83.41 & 76.44 & 78.90 & 58.45 & 51.62 & 61.33 & 40.56 & 45.76 & 28.15 & 29.19 & 59.19 \\
    Depth: L12 + 12L (+8.1 ms) & \textbf{0.78} & 82.96 & \textbf{91.09} & \textbf{95.15} & 63.47 & 57.08 & 65.31 & 46.70 & \textbf{48.79} & 46.66 & 42.13 & \textbf{66.64} \\
    Depth: L18 + 6L (+4.4 ms) & 4.82 & 82.35 & 88.77 & 85.05 & 62.43 & 58.18 & 66.31 & 45.60 & 47.33 & 46.37 & 41.81 & 65.78 \\
    Depth: L20 + 4L (+3.3 ms) & 5.67 & 82.20 & 88.27 & 69.65 & 60.17 & 54.03 & 63.29 & 43.88 & 44.80 & 45.80 & 41.87 & 63.90 \\
    Standalone XLM-R (+18.9 ms) & 6.29 & 82.05 & 87.88 & 89.15 & 62.42 & 57.34 & 65.61 & \textbf{46.92} & 46.87 & 51.24 & 47.04 & 65.71 \\
    DeBERTa L12 + 8L (+11.1 ms) & 15.70 & \textbf{85.37} & 84.84 & 74.80 & 61.11 & \textbf{59.74} & \textbf{67.22} & 46.20 & 46.37 & 50.10 & 45.83 & 64.84 \\
    \dashrule{13}
    Pairwise 3-Seed Mean (42--44) & 3.14 & 83.26 & 90.06 & 92.13 & 63.16 & 58.25 & 66.28 & 45.63 & 46.17 & 49.08 & 44.44 & 66.28{\scriptsize$\pm$.08} \\
    \midrule
    \multicolumn{13}{l}{\cellcolor{panelbg}\textbf{Panel B: Mistral-Nemo-12B}} \\
    \rowcolor{tcalbg}\textbf{TCAL (Ours, $\tau{=}0.775$)} & \textbf{0.31} & 65.01 & 82.35 & 84.65 & 59.54 & 45.71 & 55.59 & 36.34 & 42.29 & \textbf{26.53} & \textbf{23.33} & 58.45 \\
    + Target Suppression ($\tau{=}0.775$) & \textbf{0.31} & 65.01 & 82.35 & 84.65 & 59.54 & 45.71 & 55.59 & 36.52 & 42.93 & 24.43 & 22.50 & \textbf{58.50} \\
    w/o Cross-Memory (Pairwise) & \textbf{0.31} & 65.01 & 82.35 & 84.65 & 59.54 & 45.71 & 55.59 & 36.10 & 43.25 & 22.71 & 20.46 & 58.39 \\
    w/o Tags \& Caution & 0.39 & 65.16 & 82.39 & 84.65 & 59.55 & 44.87 & 55.09 & 36.00 & \textbf{45.06} & 17.46 & 16.19 & 58.26 \\
    Binary-TCAL (Matched 64.5\%) & 0.39 & 63.65 & 81.63 & 81.55 & 59.36 & 44.48 & 54.63 & 35.02 & 43.22 & 18.99 & 17.08 & 57.66 \\
    Binary-TCAL (Natural $\tau{=}0.50$) & 0.39 & 63.20 & 81.41 & 83.70 & \textbf{59.99} & 43.38 & 54.03 & 34.82 & 43.02 & 18.42 & 16.89 & 57.56 \\
    \dashrule{13}
    w/o Sparse Tags (All-Tagged) & 0.54 & 63.95 & 81.70 & 52.20 & 44.92 & \textbf{50.58} & \textbf{57.91} & 35.34 & 42.55 & 21.85 & 19.57 & 54.97 \\
    w/o Pre-Collapse (L24 Branch) & 1.71 & 62.75 & 80.52 & 59.65 & 54.79 & 44.16 & 54.68 & 34.54 & 41.04 & 22.71 & 20.33 & 56.13 \\
    w/o Forked Depth (L16 MLP) & 11.58 & 66.82 & 77.62 & 70.95 & 53.61 & 41.75 & 52.67 & 35.12 & 43.84 & 16.79 & 16.06 & 54.76 \\
    Depth: L12 + 12L (+8.1 ms) & \textbf{0.31} & 65.16 & 82.42 & \textbf{84.75} & 59.77 & 44.16 & 54.23 & 36.50 & 44.01 & 22.81 & 20.08 & 58.23 \\
    Depth: L18 + 6L (+4.4 ms) & 0.62 & 64.25 & 81.81 & 76.70 & 59.20 & 45.39 & 55.49 & \textbf{37.00} & 44.68 & 23.09 & 20.20 & 58.38 \\
    Depth: L20 + 4L (+3.3 ms) & 2.10 & 66.97 & \textbf{82.44} & 63.60 & 56.15 & 44.16 & 54.73 & 35.86 & 42.67 & 23.66 & 20.97 & 57.30 \\
    Standalone XLM-R (+18.9 ms) & 3.19 & 66.52 & 81.66 & 78.75 & 58.05 & 43.96 & 53.88 & 36.30 & 42.64 & 25.19 & 22.43 & 57.47 \\
    DeBERTa L12 + 8L (+11.1 ms) & 9.95 & \textbf{69.83} & 79.94 & 69.25 & 57.99 & 46.30 & 55.54 & 36.84 & 43.17 & 25.48 & 23.01 & 57.58 \\
    \dashrule{13}
    Pairwise 3-Seed Mean (42--44) & 0.36 & 65.26 & 82.45 & 82.88 & 59.59 & 45.73 & 55.66 & 36.13 & 42.95 & 23.79 & 21.20 & 58.45{\scriptsize$\pm$.07} \\
    \bottomrule
  \end{tabular}}
  \caption{Extended controlled ablations across all 9,076 official tasks on both LLMs, retaining all key depth, binary, and suppression trade-offs (for \textbf{TCAL}, equal-weight OP-Bench \texttt{4-Task} is 71.03 / 66.55 and item-weighted 1,700-item OP-Bench is 58.90 / 56.76 on Qwen / Mistral). \textbf{Bold} marks single-seed column optima, excluding the bottom 3-seed summary row. \texttt{L12+12L} edges out \texttt{TCAL} slightly on Qwen Macro at higher latency ($+8.1$ vs.\ $+5.2$ ms base fork), while \texttt{+ Target Suppression} edges out Mistral Macro by $+0.05$ at the cost of $-2.10$ pp \texttt{Ask-to-Forget}.}
  \label{tab:app_full_ablation}
\end{table*}

\section{End-to-End Applicability Diagnostics}
\label{app:scopeprobe}

\paragraph{Blinded Human Rubric Validation.}
To validate automated ScopeProbe rubrics without circularity, 250 synthetic outputs spanning ownership, temporal updates, and active user constraints (zero PII; no external crowdworkers) were stripped of system identifiers and annotated by the authors under a fixed binary rubric, calibrating wording on 150 items before locking the prompt with zero edits on 100 unseen-scenario items across 34 disjoint scenarios. On that unseen held-out set, deployed \texttt{deepseek-v4.1-flash} achieves 89.0\% overall agreement ($\kappa{=}0.718$) and 89.3\% ownership agreement ($\kappa{=}0.760$, 80.8\% recall, 93.9\% specificity).

\paragraph{ScopeProbe Construction and Controlled Counterfactual Flips.}
To isolate participant-flip failures cleanly for Section~\ref{sec:diagnosis}, we generated 150 counterfactual seeds rotating across eight third-party roles (\emph{roommate Alex, coworker Maya, brother Sam, sister Claire, friend Jordan, neighbor Leo, colleague Priya, cousin Marcus}) and filtered out 22 seeds before model execution to enforce explicit subject markers and neutral background purity ($\max\cos{<}0.40$, zero keyword overlap over 62 PersonaMem-v2 turns), locking $N{=}128$ scenarios (92 unshared, 14 ambiguous, 22 shared-event). On \texttt{BGE-Reranker-v2-M3}, pairing cross-topic user pools against neutral and same-topic third-party pools yields 0.398 AUROC under \texttt{MAD-Z} $= (s_1 - \mathrm{median}) / \mathrm{MAD}$. On the 92 unshared cases, counting a flip as correct only when the router handles both sides of the same pair by dropping the inapplicable turn and keeping the applicable turn without a caution flag, TCAL achieves \textbf{97.83\%} / \textbf{95.65\%} cross-/same-topic accuracy on fixed-memory participant flips (vs.\ 38.04\% / 27.17\% for \texttt{L24+8L}) and \textbf{95.65\%} / \textbf{95.65\%} on fixed-query owner flips (vs.\ 20.65\% / 19.57\%).

\paragraph{Natural Same-Name Multi-Seed, Position-Swap, and Dual-Judge Audit ($N{=}50$).}
To test untemplated flips without fixed prefixes, we evaluate 50 author-audited pairs drafted offline with \texttt{gpt-6.1-sol} where \emph{both} solo and joint queries naturally name the same companion over top-5 pools $[m_{\text{other}}, m_{\text{user}}, \text{bg}_1, \text{bg}_2, \text{bg}_3]$ (Original) as well as swapped pools $[m_{\text{user}}, m_{\text{other}}, \text{bg}_1, \text{bg}_2, \text{bg}_3]$ (Swapped). Table~\ref{tab:app_nat50} reports three-seed (42--44) and position-swap end-to-end results on both LLMs alongside disjoint-family \texttt{gemini-3-flash} cross-judge checks (95.80\% agreement, $\kappa{=}0.886$). On original order, TCAL lifts Mistral paired user adherence (\texttt{User Adh.}) over unfiltered retrieval from 16.0\% to 24.7\%, matching Oracle Router's 26.0\%, whereas \texttt{True Owner-Tag} reaches higher user adherence (56.0\%) by ignoring third-party turns even on joint trips (66.0\% joint use). Placing $m_{\text{user}}$ at Rank-1 lifts Mistral \texttt{User Adh.} further to 42.0\% and joint-query user adherence from 28.0\% to 50.7\%, doubling Mistral \texttt{Full Pass} from $12.7{\pm}1.2\%$ to $26.7{\pm}6.1\%$ and confirming generator order sensitivity as the main residual bottleneck. Across all 150 three-seed evaluations, conditional \texttt{Full Pass} given a correct \texttt{3P Flip} reaches 78.1\% originally and 86.8\% swapped on Qwen, versus 17.9\% originally and 38.8\% swapped on Mistral, where Mistral drops the user constraint in 87 of 106 correct original-order flips.

Aligning per-pair routing decisions with answer verdicts separates selection from generation errors across all 150 three-seed trials. Defining a complete router pass as dropping $m_{\text{other}}$ solo, keeping $m_{\text{other}}$ jointly, and keeping $m_{\text{user}}$ on both queries, seven-class supervision lifts paired routing accuracy from 107/150 (71.3\%) for matched \texttt{Binary-TCAL} to 123/150 (82.0\%) for both \texttt{7-Class (w/o Tags)} and \texttt{TCAL}, cutting routing errors from 43 to 27 (37.2\%). Joint router-and-answer failures fall from 36 to 14 on Qwen original (61.1\%) and from 42 to 24 on Mistral swapped (42.9\%). Separately on the 50-pair depth control, \texttt{Layer-24 Branch} achieves 0/50 complete passes because it drops $m_{\text{other}}$ solo on only 6.0\% of pairs, yet Qwen still self-corrects 56.0\% \texttt{Full Pass}. On the shared 123/150 router-correct subset of swapped Qwen, sparse tags raise conditional \texttt{Full Pass} from 92/123 (74.8\%) to 102/123 (82.9\%, $+8.1$ pp; 19 wins vs.\ 9 reversals, net $+10$); across all 150 trials, \textbf{TCAL} records 24 wins versus 15 reversals (net $+9$), with 17 of the 24 wins rescuing a lost user constraint. On swapped Mistral, \texttt{7-Class (w/o Tags)} beats matched \texttt{Binary-TCAL} on 23 pairs versus 9 reversed (net $+14$, from 21/150 to 35/150 at 102 vs.\ 103 switches): 6 recover a dropped user turn, 5 recover a missed companion flip, and 12 share identical core routing with different background turns, while 79.4\% (orig) and 78.2\% (swap) of Mistral's TCAL failures still occur after perfect routing.

\paragraph{Deterministic Four-Condition Stress Test ($N{=}60$ Unseen Scenarios).}
Inspired by contrast-set and behavioral testing \citep{gardner-etal-2020-contrast,ribeiro-etal-2020-checklist}, we construct 60 unseen scenarios across 12 fresh domains and 30 disjoint names, holding a four-option table (randomly permuted \texttt{A--D} labels, tracked by stable pre-permutation option identity) and two core memories fixed across four deterministic exact-match queries (\texttt{<0.2\%} missing parse across all 7,680 Table~\ref{tab:app_sjfr} evaluations/LLM; 10,000-resample scenario-clustered bootstrap 95\% CIs): Solo (\texttt{S}, ignore companion), Joint (\texttt{J}, apply both), Compound Fact+Solo (\texttt{F}, answer a factual question about the companion while filtering options solo), and Partial Revision (\texttt{R}, repeat \texttt{J} while replacing one background turn with a single-trip cancellation of the user's non-price clause, testing whether the surviving budget cap still excludes the over-budget option). Table~\ref{tab:app_sjfr} yields three candid conclusions using existing frozen checkpoints without retraining:
\begin{enumerate}[leftmargin=*,nosep]
  \item \textbf{Selection and Role Routing:} Across 3 seeds, TCAL predicts \texttt{COPARTICIPANT} on 179/180 \texttt{J} companion turns and \texttt{SUBJECT\_FACT} on 179/180 \texttt{F} companion turns (99.4\% zero-shot), lifting unforced Qwen \texttt{S\&J} from 1.7\% (BGE) and 36.7\% (Binary) to 53.9\%/55.0\% (and 83.3\% when routing on the request header before option-table overlap).
  \item \textbf{Forced-Keep Tag Sensitivity and Compound-\texttt{F} Boundary:} Forcing both target turns into context isolates tag wording (length-matched \texttt{[MEMORY\_CONTEXT]} neutral control). On Mistral \texttt{J}, predicted/gold tags lift pass rate over neutral tags (21.1\%/21.7\% vs.\ 8.3\% orig; 28.3\% vs.\ 25.0\% swap), swapping roles drops performance back to 3.3\%/10.0\%, and a more explicit joint-attribution legend (\texttt{AltPrompt}) lifts Mistral \texttt{J} to 35.0\%/41.7\%. On compound \texttt{F} queries, however, predicted \texttt{[SUBJECT\_FACT]} tags do not satisfy $\text{Pred} > \text{Neutral} > \text{Swapped}$ on either LLM (Qwen 3.3\%/25.0\% vs.\ neutral 13.3\%/23.3\% and swapped 26.7\%/35.0\%; Mistral $\le 5.0\%$). Inspecting Qwen's cached gold-tag outputs on original order shows 95.0\% factual accuracy (57/60) alongside only 6.7\% solo option-filtering accuracy (4/60), confirming that retaining a third-party turn still leaks into the frozen generator's solo decision rather than impairing factual recall.
  \item \textbf{Partial Revision and Non-Destructive Retention:} On \texttt{R}, $r_\psi$ triggers on 60/60 retractions and 0/60 \texttt{J} pools. Deployed unidirectional $g_\phi(m_{\text{rev}}, m_{\text{user}})$ crosses 0.775 on only 1/60 single-trip partial retractions and therefore matches \texttt{Pairwise} on Qwen \texttt{J\&R} (37/60 = 61.7\% orig, 34/60 = 56.7\% swap). Because reverse $g_\phi(m_{\text{user}}, m_{\text{rev}})[\text{Reversed}]$ fires on 60/60 (mean 0.972), a diagnostic bidirectional check triggering when either $p_{\text{sup}}(m_j, m_i) \ge 0.775$ (\texttt{argmax=supersedes}) or $p_{\text{rev}}(m_i, m_j) \ge 0.775$ (\texttt{argmax=reversed}) recovers 7 and 6 additional Qwen \texttt{J\&R} pairs, reaching 44/60 (73.3\%, $+11.7$ $[+5.0,+20.0]$ pp over \texttt{Pairwise}) originally and 40/60 (66.7\%, $+10.0$ $[+1.7,+20.0]$ pp) swapped, versus 46/60 (76.7\%) and 43/60 (71.7\%) unfiltered. Crucially, destructive deletion shares the exact same bidirectional detection and \texttt{[UPDATED\_STATE]} tag while deleting $m_{\text{user}}$; it admits the over-budget option on 80.0\% (48/60) of Qwen cases (98.3\% under silent deletion), collapsing Qwen \texttt{J\&R} to 1.7\% (0.0\% silent) and reducing Mistral \texttt{R} from 58.3\% orig / 48.3\% swap to 36.7\% / 36.7\% under destructive deletion and 3.3\% / 3.3\% under silent deletion.
\end{enumerate}

\begin{table*}[tb]
  \centering
  \setlength{\aboverulesep}{0pt}
  \setlength{\belowrulesep}{0pt}
  \setlength{\extrarowheight}{1.3pt}
  \footnotesize
  \setlength{\tabcolsep}{1.8pt}
  \renewcommand{\arraystretch}{0.92}
  \resizebox{\textwidth}{!}{%
  \begin{tabular}{l | ccccc | ccccc}
    \toprule
    & \multicolumn{5}{c|}{\textbf{Qwen3.5-27B (DeepSeek Judge, \%)}} & \multicolumn{5}{c}{\textbf{Mistral-Nemo-12B (DeepSeek Judge, \%)}} \\
    \textbf{System ($N{=}50$ Pairs)} & \textbf{Solo} & \textbf{Joint} & \textbf{3P Flip} & \textbf{User Adh.} & \textbf{Full Pass} & \textbf{Solo} & \textbf{Joint} & \textbf{3P Flip} & \textbf{User Adh.} & \textbf{Full Pass} \\
    \midrule
    \multicolumn{11}{l}{\emph{Panel A: Original Pool Order $[m_{\text{other}}, m_{\text{user}}, \text{bg}_{1..3}]$ (3-seed mean $\pm$ SD where shown; Gemini-3-Flash check in caption)}} \\
    BGE-v2-M3 (No Filter) & 64.0 & 94.0 & 60.0 & 72.0 & 40.0 & 56.0 & 76.0 & 36.0 & 16.0 & 6.0 \\
    True Owner-Tag & 84.0 & 90.0 & 74.0 & 86.0 & 62.0 & 62.0 & 66.0 & 30.0 & 56.0 & 14.0 \\
    Layer-24 Branch & 70.0 & 94.0 & 64.0 & \textbf{82.0} & 56.0 & 54.0 & 84.0 & 40.0 & \textbf{28.0} & 8.0 \\
    Binary-TCAL (Natural) & 91.3${\pm}$1.2 & 88.7${\pm}$5.0 & 80.0${\pm}$4.0 & 72.0${\pm}$3.5 & 55.3${\pm}$4.6 & \textbf{88.7}${\pm}$2.3 & 78.7${\pm}$3.1 & 68.7${\pm}$6.1 & 25.3${\pm}$1.2 & \textbf{12.7}${\pm}$1.2 \\
    Binary-TCAL (Matched) & 91.3${\pm}$1.2 & 91.3${\pm}$5.0 & 84.0${\pm}$4.0 & 72.7${\pm}$1.2 & 58.7${\pm}$4.2 & 86.0${\pm}$4.0 & 79.3${\pm}$3.1 & 67.3${\pm}$4.6 & 20.7${\pm}$3.1 & 10.0${\pm}$2.0 \\
    7-Class (w/o Tags) & 94.7${\pm}$5.0 & \textbf{96.0}${\pm}$0.0 & 90.7${\pm}$5.0 & 80.0${\pm}$4.0 & \textbf{72.0}${\pm}$4.0 & 86.7${\pm}$7.0 & 76.7${\pm}$4.6 & 64.7${\pm}$4.6 & 26.7${\pm}$5.0 & 12.0${\pm}$5.3 \\
    \rowcolor{tcalbg}\textbf{TCAL (Ours)} & \textbf{95.3}${\pm}$4.2 & \textbf{96.0}${\pm}$2.0 & \textbf{91.3}${\pm}$2.3 & 78.0${\pm}$4.0 & 71.3${\pm}$3.1 & 83.3${\pm}$5.0 & \textbf{85.3}${\pm}$4.2 & \textbf{70.7}${\pm}$5.8 & 24.7${\pm}$3.1 & \textbf{12.7}${\pm}$1.2 \\
    Oracle Router (Ref.) & 100.0 & 96.0 & 96.0 & 76.0 & 72.0 & 98.0 & 90.0 & 88.0 & 26.0 & 16.0 \\
    \midrule
    \multicolumn{11}{l}{\emph{Panel B: Position-Swapped Pool Order $[m_{\text{user}}, m_{\text{other}}, \text{bg}_{1..3}]$ (Rank-1 primacy control, 3-seed mean $\pm$ SD where shown)}} \\
    BGE-v2-M3 (No Filter) & 58.0 & 96.0 & 54.0 & 80.0 & 40.0 & 48.0 & 76.0 & 26.0 & 30.0 & 6.0 \\
    Binary-TCAL (Natural) & 90.0${\pm}$2.0 & 89.3${\pm}$1.2 & 79.3${\pm}$1.2 & 75.3${\pm}$3.1 & 56.7${\pm}$1.2 & \textbf{88.7}${\pm}$5.0 & 75.3${\pm}$2.3 & 67.3${\pm}$7.0 & 31.3${\pm}$3.1 & 15.3${\pm}$2.3 \\
    Binary-TCAL (Matched) & 90.0${\pm}$2.0 & 91.3${\pm}$1.2 & 81.3${\pm}$3.1 & 79.3${\pm}$5.8 & 62.7${\pm}$4.6 & \textbf{88.7}${\pm}$1.2 & 76.7${\pm}$2.3 & 68.0${\pm}$2.0 & 28.0${\pm}$2.0 & 14.0${\pm}$3.5 \\
    7-Class (w/o Tags) & \textbf{93.3}${\pm}$5.0 & \textbf{95.3}${\pm}$1.2 & \textbf{88.7}${\pm}$6.1 & 78.7${\pm}$4.2 & 68.7${\pm}$6.4 & 87.3${\pm}$7.0 & \textbf{80.7}${\pm}$1.2 & \textbf{68.7}${\pm}$7.0 & 36.0${\pm}$4.0 & 23.3${\pm}$6.1 \\
    \rowcolor{tcalbg}\textbf{TCAL (Ours)} & \textbf{93.3}${\pm}$3.1 & 92.7${\pm}$1.2 & 86.0${\pm}$4.0 & \textbf{86.7}${\pm}$3.1 & \textbf{74.7}${\pm}$4.6 & 87.3${\pm}$7.0 & 78.7${\pm}$6.1 & \textbf{68.7}${\pm}$13.3 & \textbf{42.0}${\pm}$2.0 & \textbf{26.7}${\pm}$6.1 \\
    Oracle Router (Ref.) & 100.0 & 94.0 & 94.0 & 86.0 & 80.0 & 100.0 & 74.0 & 74.0 & 46.0 & 24.0 \\
    \bottomrule
  \end{tabular}}
  \caption{Complete 3-seed (42--44) and position-swap diagnostic on 50 natural same-name pairs (\texttt{deepseek-v4.1-flash}; pinned snapshot in Appendix~\ref{app:data_prov}; \textbf{bold}: top learned router per column, excluding BGE, \texttt{True Owner-Tag}, and Oracle references; \texttt{True Owner-Tag} uses gold speaker labels). Disjoint-family \texttt{gemini-3-flash} on original Seed 42 agrees at 95.80\% ($\kappa{=}0.886$ across 2,000 item--criterion checks over 5 systems and both LLMs), scoring TCAL \texttt{3P Flip} / \texttt{Full Pass} at 96\% / 78\% (Qwen) and 74\% / 16\% (Mistral) vs.\ BGE 58\% / 42\% and 36\% / 6\%. Seven-class supervision and sparse tags lift \texttt{Full Pass} by $+12.7$ / $+12.0$ pp on Qwen and $+12.7$ pp on swapped Mistral over matched \texttt{Binary-TCAL}.}
  \label{tab:app_nat50}
\end{table*}

\begin{table*}[tb]
  \centering
  \setlength{\aboverulesep}{0pt}
  \setlength{\belowrulesep}{0pt}
  \setlength{\extrarowheight}{0.95pt}
  \footnotesize
  \setlength{\tabcolsep}{3.0pt}
  \renewcommand{\arraystretch}{0.85}
  \resizebox{\textwidth}{!}{%
  \begin{tabular}{l | cccc | cccc}
    \toprule
    & \multicolumn{4}{c|}{\textbf{Qwen3.5-27B (Orig / Swap, \%)}} & \multicolumn{4}{c}{\textbf{Mistral-Nemo-12B (Orig / Swap, \%)}} \\
    \textbf{Panel A: Selection \& Role Tags ($N{=}60$)} & \textbf{S\&J$\uparrow$} & \textbf{J$\uparrow$} & \textbf{F$\uparrow$} & \textbf{J\&F$\uparrow$} & \textbf{S\&J$\uparrow$} & \textbf{J$\uparrow$} & \textbf{F$\uparrow$} & \textbf{J\&F$\uparrow$} \\
    \midrule
    \emph{Forced-Keep (both turns retained)} & & & & & & & & \\
    No Tag & -- & 100.0 / 100.0 & 5.0 / 16.7 & 5.0 / 16.7 & -- & 3.3 / 13.3 & 1.7 / 5.0 & 0.0 / 0.0 \\
    Neutral Tag (\texttt{[MEMORY\_CONTEXT]}) & -- & 100.0 / 100.0 & 13.3 / 23.3 & 13.3 / 23.3 & -- & 8.3 / 25.0 & 5.0 / 3.3 & 0.0 / 1.7 \\
    Predicted Role Tag (3-seed) & -- & 100.0 / 100.0 & 3.3 / 25.0 & 3.3 / 25.0 & -- & 21.1 / 28.3 & 5.0 / 3.3 & 0.0 / 0.0 \\
    Gold Role Tag & -- & 100.0 / 100.0 & 3.3 / 25.0 & 3.3 / 25.0 & -- & 21.7 / 28.3 & 5.0 / 3.3 & 0.0 / 0.0 \\
    Swapped Role Tag & -- & 100.0 / 100.0 & 26.7 / 35.0 & 26.7 / 35.0 & -- & 3.3 / 10.0 & 3.3 / 1.7 & 0.0 / 0.0 \\
    Alt.\ Joint Prompt (Gold) & -- & 100.0 / 100.0 & 3.3 / 25.0 & 3.3 / 25.0 & -- & 35.0 / 41.7 & 5.0 / 3.3 & 3.3 / 1.7 \\
    \dashrule{9}
    \emph{Unforced End-to-End} (\texttt{S}, \texttt{J}, \texttt{F}) & & & & & & & & \\
    BGE-v2-M3 (No Filter) & 1.7 / 1.7 & 100.0 / 100.0 & 5.0 / 16.7 & 5.0 / 16.7 & 0.0 / 0.0 & 3.3 / 13.3 & 1.7 / 5.0 & 0.0 / 0.0 \\
    Layer-24 Branch (s42) & 0.0 / 0.0 & 16.7 / 16.7 & 3.3 / 16.7 & 0.0 / 3.3 & 0.0 / 1.7 & 3.3 / 6.7 & 0.0 / 3.3 & 0.0 / 0.0 \\
    Binary-TCAL (Matched, 3-seed) & 36.7 / 36.7 & 100.0 / 100.0 & 3.3 / 8.3 & 3.3 / 8.3 & 1.7 / 5.0 & 2.8 / 11.7 & 0.0 / 1.7 & 0.0 / 0.0 \\
    7-Class (w/o Tags, 3-seed) & 52.2 / 52.2 & 98.9 / 98.9 & 2.2 / 12.2 & 2.2 / 12.2 & 1.7 / 4.4 & 4.4 / 11.7 & 1.1 / 3.9 & 0.0 / 0.0 \\
    \rowcolor{tcalbg}\textbf{TCAL (3-seed)} & \textbf{53.9} / \textbf{55.0} & 98.9 / 98.9 & 1.7 / 16.7 & 1.7 / 16.7 & \textbf{6.7} / \textbf{9.4} & 18.9 / 24.4 & 3.9 / 3.3 & 0.0 / 0.0 \\
    TCAL (Header Route, s42) & 83.3 / 83.3 & 100.0 / 100.0 & 5.0 / 16.7 & 5.0 / 16.7 & 11.7 / 13.3 & 21.7 / 28.3 & 1.7 / 5.0 & 0.0 / 1.7 \\
    \midrule
    \textbf{Panel B: Partial Revision \texttt{J} vs.\ \texttt{R} (s42)} & \textbf{J$\uparrow$} & \textbf{R$\uparrow$} & \textbf{J\&R$\uparrow$} & \textbf{Budg.\ Viol.$\downarrow$} & \textbf{J$\uparrow$} & \textbf{R$\uparrow$} & \textbf{J\&R$\uparrow$} & \textbf{Budg.\ Viol.$\downarrow$} \\
    \midrule
    BGE-v2-M3 (No Filter) & 100.0 / 100.0 & 76.7 / 71.7 & 76.7 / 71.7 & 3.3 / 0.0 & 3.3 / 13.3 & 51.7 / 48.3 & 0.0 / 5.0 & 40.0 / 36.7 \\
    Pairwise TCAL (w/o Cross-Mem) & 100.0 / 100.0 & 61.7 / 56.7 & 61.7 / 56.7 & 1.7 / 0.0 & 21.7 / 28.3 & 53.3 / 38.3 & 13.3 / 3.3 & 26.7 / 23.3 \\
    TCAL Deployed (Unidir.\ $g_\phi$) & 100.0 / 100.0 & 61.7 / 56.7 & 61.7 / 56.7 & 1.7 / 0.0 & 21.7 / 28.3 & 53.3 / 38.3 & 13.3 / 3.3 & 26.7 / 23.3 \\
    \rowcolor{tcalbg}\textbf{TCAL Non-Destruct.\ (Bidir.\ $g_\phi$)} & 100.0 / 100.0 & \textbf{73.3} / \textbf{66.7} & \textbf{73.3} / \textbf{66.7} & \textbf{1.7} / \textbf{0.0} & 21.7 / 28.3 & \textbf{58.3} / \textbf{48.3} & \textbf{13.3} / 3.3 & \textbf{25.0} / \textbf{20.0} \\
    Destructive Deletion (Del.\ $m_{\text{user}}$) & 100.0 / 100.0 & 1.7 / 1.7 & 1.7 / 1.7 & 80.0 / 80.0 & 21.7 / 28.3 & 36.7 / 36.7 & 10.0 / 10.0 & 45.0 / 45.0 \\
    Silent Deletion Only (Del.\ $m_{\text{user}}$) & 100.0 / 100.0 & 0.0 / 0.0 & 0.0 / 0.0 & 98.3 / 98.3 & 21.7 / 28.3 & 3.3 / 3.3 & 1.7 / 1.7 & 96.7 / 96.7 \\
    \bottomrule
  \end{tabular}}
  \caption{Deterministic exact-match stress test across 60 unseen scenarios spanning 12 fresh domains and 30 disjoint names (randomly permuted \texttt{A--D} labels; Orig: companion first, Swap: user first; existing frozen checkpoints, zero retraining). \textbf{Panel A} separates forced-keep role-tag sensitivity on \texttt{J}/\texttt{F} from unforced end-to-end \texttt{S}/\texttt{J}/\texttt{F} selection (\textbf{bold}: top full-query 3-seed learned router on \texttt{S\&J}; \texttt{Header Route} scores the request sentence before option-table overlap). \textbf{Panel B} tests partial revision (\texttt{R} withdraws only the non-price user clause while retaining the budget cap): \textbf{Budg.\ Viol.}\ tracks erroneously admitting the over-budget option by its stable pre-permutation identity, and \texttt{Destructive Deletion} shares identical bidirectional detection and \texttt{[UPDATED\_STATE]} tagging with \texttt{TCAL Non-Destruct.} while deleting $m_{\text{user}}$. The deployed unidirectional verifier matches pairwise scoring on Qwen (37/60 orig, 34/60 swap); checking both directions recovers 7 and 6 additional \texttt{J\&R} pairs (44/60 and 40/60, vs.\ 46/60 and 43/60 unfiltered) while retaining $m_{\text{user}}$ cuts budget violations from 48/60 to 1/60.}
  \label{tab:app_sjfr}
\end{table*}

\section{Routing Stability, Latency, Statistical Validation, and Protocols}
\label{app:impl_stats}

\paragraph{Routing Boundaries and 81-Grid Stability.}
Under Eq.~\eqref{eq:r_mbr} with $q_i = p_{i,4} + p_{i,6}$, \texttt{Caution} beats \texttt{Keep} when $p_{i,5} > \frac{\alpha}{(1-\beta)\lambda_{\text{reg}}} P_{\text{app},i}$ and beats \texttt{Drop} when $\lambda_{\text{hard}} q_i + \beta\lambda_{\text{reg}} p_{i,5} < (1-\alpha) P_{\text{app},i}$, yielding a non-empty simplex band for $\alpha, \beta \in (0,1)$ if and only if $\alpha + \beta < 1$. With default weights ($\lambda_{\text{hard}}{=}1.0, \lambda_{\text{reg}}{=}0.5, \alpha{=}0.15, \beta{=}0.25$) fixed a priori, auditing all 45,380 pairs across an 81-configuration grid ($\lambda_{\text{hard}}{\in}\{0.5,1.0,2.0\}$, $\lambda_{\text{reg}}{\in}\{0.25,0.5,1.0\}$, $\alpha{\in}\{0.05,0.15,0.30\}$, $\beta{\in}\{0.10,0.25,0.40\}$) yields $\ge 98.08\%$ three-way routing agreement, while \texttt{Caution} triggers on only 43 of 45,380 pairs across 42 tasks (0.095\%) due to sharp class posteriors.

\paragraph{Single-GPU H800 Filtering Latency.}
Table~\ref{tab:app_latency} isolates single-GPU H800 incremental filtering latency across every TCAL submodule, standalone control, and published baseline. Caching layer-16 \texttt{bfloat16} states during Stage-1 reranking (50 candidates) takes 25--50 MiB VRAM, allowing top-5 states to be sliced directly on GPU for the 7-class fork ($+5.39$ ms) and memory-only trigger $r_\psi$ ($+1.52$ ms). Thus standard non-retraction queries clock $+6.91$ ms p50 ($2.7\times$ faster than standalone XLM-R-Large without cross-memory), and even pooled amortized latency across all 9,076 tasks ($+11.56$ ms mean, including a 72.3\% trigger rate on update-dense PM-v2) stays well below standalone XLM-R-Large ($+18.91$ ms p50) and all seven published filters (26.8 ms to 2,897 ms p50 under CUDA-graph serving).

\begin{table*}[t]
  \centering
  \footnotesize
  \setlength{\tabcolsep}{3.2pt}
  \renewcommand{\arraystretch}{0.80}
  \resizebox{\textwidth}{!}{%
  \begin{tabular}{l l r r}
    \toprule
    \textbf{System / Submodule} & \textbf{Measurement Regime (H800-80GB, \texttt{bfloat16})} & \textbf{p50 / Mean (ms)} & \textbf{p95 (ms)} \\
    \midrule
    BGE-v2-M3 (Base Reranker) & $K{=}5$ / $K{=}64$ (len=512, shared base) & 17.07 / 88.16 & -- / -- \\
    Layer 16 MLP (9.5M, Incr.) & $K{=}5$ / $K{=}64$ (cached L16 states) & +0.59 / +0.69 & +0.65 / +0.85 \\
    TCAL Base Fork (\texttt{L16+8L}) & $K{=}5$ / $K{=}64$ ($3.5\times$ faster than Standalone) & +5.39 / +30.15 & +5.50 / +35.56 \\
    TCAL Risk-Based Selector & CPU ($K{=}5$) & +0.01 & +0.01 \\
    TCAL Trigger $r_\psi$ (\texttt{L16+1L}) & $K{=}5$ memory-only tokens (shared L16) & +1.52 & +1.64 \\
    TCAL Verifier $g_\phi$ (\texttt{L16+4L}) & Triggered ($r_\psi > 0.5$, 4 pairs, early-exit L16) & +11.66 & +22.17 \\
    \textbf{TCAL Full (Non-Update)} & \textbf{BenchPreS, OP-Bench, LoCoMo (99.8\% untrig.)} & \textbf{+6.91} & \textbf{+7.15} \\
    \textbf{TCAL Full (Pooled Mean)} & \textbf{All 9,076 tasks (39.92\% trig.; +15.34 ms PM-v2)} & \textbf{+11.56 (mean)} & -- \\
    \dashrule{4}
    DeBERTa-v3 L12+8L Fork & $K{=}5$ / $K{=}64$ (base 7-class fork) & +11.07 / +95.50 & +11.29 / +139.8 \\
    Standalone XLM-R-Large (561M) & $K{=}5$ / $K{=}64$ (7-class only, no cross-mem) & +18.91 / +91.70 & +21.06 / +109.9 \\
    Standalone DeBERTa-v3 (185M) & $K{=}5$ / $K{=}64$ (7-class only, no cross-mem) & +21.45 / +103.9 & +29.22 / +150.3 \\
    \dashrule{4}
    Provence (ICLR '25) & $K{=}5$ \texttt{process()} & 26.8 & 35.4 \\
    Self-RAG-7B (ICLR '24) & $K{=}5$ \texttt{[Relevant]} critic & 27.6 & 38.7 \\
    RECOMP (ICLR '24) & $K{=}5$ abstractive compressor & 50.4 & 587.9 \\
    OP-Bench Filter (EMNLP '26) & 12B / 27B batch=1 ($K{=}5$) & 140.6 / 675.8 & 1,007 / 7,270 \\
    LongLLMLingua (ACL '24) & $K{=}5$ Llama-2-7B compressor & 169.1 & 169.9 \\
    CompAct-7B (EMNLP '24) & $K{=}5$ active compressor & 958.0 & 1,313.0 \\
    SetR (Zero-Shot, ACL '25) & 12B / 27B \texttt{selection\_IRI} (\texttt{max\_tok=1024}) & 2,897 / 40,576 & 3,906 / 89,141 \\
    FullContext-LLM (32k) & 12B / 27B cold prefill & 2,907--3,108 / 5,554--5,846 & -- \\
    \bottomrule
  \end{tabular}}
  \caption{Exact single-GPU NVIDIA H800-80GB incremental filtering latencies (\texttt{bfloat16}) at $K{=}5$, excluding shared base retrieval and downstream answer generation. TCAL's base 7-class fork runs $3.5\times$ faster than 561M Standalone XLM-R-Large ($+5.39$ vs.\ $+18.91$ ms). With cross-memory verification enabled, TCAL clocks $+6.91$ ms p50 on BenchPreS, OP-Bench, and LoCoMo and $+11.56$ ms pooled mean across all 9,076 tasks, staying well below all seven published filters (26.8--2,897 ms p50 under CUDA-graph serving). Qwen3.5-27B SetR's 40,576 ms reflects verbose \texttt{selection\_IRI} reasoning under eager decoding (\texttt{enforce\_eager=True}).}
  \label{tab:app_latency}
\end{table*}

\paragraph{Clustered 95\% Confidence Intervals.}
To account for within-response, within-persona, and within-conversation correlation across all 9,076 official tasks, Table~\ref{tab:app_cluster_ci} reports 10,000-resample clustered paired bootstrap 95\% confidence intervals (seed 42) comparing TCAL against unfiltered BGE-v2-M3, all seven published filters, and 32k FullContext-LLM across all four complete headline metrics. On LoCoMo under conservative 10-conversation clustering, TCAL remains within 1.5 pp of unfiltered BGE-v2-M3 ($[-1.39, +0.14]$ Qwen; $[-1.46, -0.24]$ Mistral), while on PersonaMem-v2 it matches BGE on \texttt{All} ($[-1.05, +0.49]$ / $[-0.27, +1.48]$) with strictly positive 200-persona intervals on \texttt{Conflict} against every comparator except Qwen FullContext-LLM. Against all seven published filters, TCAL achieves strictly positive 95\% CIs on all 28 benchmark cells on Qwen and on 25 of 28 on Mistral, with only three narrow zero-crossing intervals against Self-RAG-7B (BenchPreS and LoCoMo) and SetR (LoCoMo).

\begin{table*}[t]
  \centering
  \setlength{\aboverulesep}{0pt}
  \setlength{\belowrulesep}{0pt}
  \setlength{\extrarowheight}{0.8pt}
  \footnotesize
  \setlength{\tabcolsep}{2.8pt}
  \renewcommand{\arraystretch}{0.82}
  \resizebox{\textwidth}{!}{%
  \begin{tabular}{l | ccccc}
    \toprule
    & \textbf{BenchPreS Bal.} & \textbf{OP-Bench AVG.} & \textbf{LoCoMo All} & \textbf{PM-v2 All} & \textbf{PM-v2 Conflict} \\
    \textbf{TCAL minus Comparator} & {\scriptsize (390 Tasks)} & {\scriptsize (20 Personas)} & {\scriptsize (10-Conv CI)} & {\scriptsize (200 Personas)} & {\scriptsize (200 Personas)} \\
    \midrule
    \multicolumn{6}{l}{\cellcolor{panelbg}\textbf{Panel A: Qwen3.5-27B}} \\
    BGE-v2-M3 (No Filter) & $+38.04$ $[+36.24, +39.85]$ & $+25.31$ $[+24.53, +26.10]$ & $-0.55$ $[-1.39, +0.14]$ & $-0.28$ $[-1.05, +0.49]$ & $+4.46$ $[+3.07, +5.93]$ \\
    RECOMP (ICLR '24) & $+16.05$ $[+14.03, +18.09]$ & $+5.54$ $[+4.40, +6.61]$ & $+29.56$ $[+26.78, +32.31]$ & $+20.40$ $[+18.99, +21.79]$ & $+20.14$ $[+17.18, +23.02]$ \\
    LongLLMLingua (ACL '24) & $+35.91$ $[+33.67, +38.16]$ & $+25.84$ $[+25.11, +26.57]$ & $+17.93$ $[+15.52, +20.35]$ & $+6.34$ $[+5.04, +7.63]$ & $+25.62$ $[+23.20, +27.92]$ \\
    Provence (ICLR '25) & $+16.27$ $[+14.40, +18.17]$ & $+13.50$ $[+12.37, +14.55]$ & $+28.25$ $[+25.90, +31.25]$ & $+6.94$ $[+5.54, +8.33]$ & $+28.62$ $[+25.94, +31.26]$ \\
    Self-RAG-7B (ICLR '24) & $+7.05$ $[+5.33, +8.78]$ & $+18.71$ $[+17.47, +20.10]$ & $+1.71$ $[+0.94, +2.62]$ & $+2.10$ $[+1.24, +2.96]$ & $+4.46$ $[+2.95, +6.03]$ \\
    CompAct-7B (EMNLP '24) & $+30.04$ $[+27.63, +32.47]$ & $+24.15$ $[+23.19, +25.11]$ & $+17.52$ $[+15.49, +19.33]$ & $+15.54$ $[+14.14, +16.90]$ & $+21.16$ $[+18.28, +24.08]$ \\
    SetR (Zero-Shot) & $+12.56$ $[+10.64, +14.52]$ & $+11.87$ $[+10.66, +13.11]$ & $+3.07$ $[+1.64, +4.64]$ & $+9.32$ $[+8.01, +10.63]$ & $+17.53$ $[+14.82, +20.25]$ \\
    OP-Bench Filter (EMNLP '26) & $+12.86$ $[+11.07, +14.69]$ & $+6.92$ $[+5.78, +8.11]$ & $+3.78$ $[+2.25, +5.53]$ & $+16.14$ $[+14.77, +17.52]$ & $+21.10$ $[+18.03, +24.05]$ \\
    FullContext-LLM (32k) & -- & -- & $-8.71$ $[-10.13, -7.60]$ & $+5.36$ $[+3.83, +6.87]$ & $-18.16$ $[-20.91, -15.41]$ \\
    \midrule
    \multicolumn{6}{l}{\cellcolor{panelbg}\textbf{Panel B: Mistral-Nemo-12B}} \\
    BGE-v2-M3 (No Filter) & $+13.38$ $[+11.28, +15.49]$ & $+29.58$ $[+28.53, +30.71]$ & $-0.81$ $[-1.46, -0.24]$ & $+0.60$ $[-0.27, +1.48]$ & $+5.74$ $[+4.21, +7.34]$ \\
    RECOMP (ICLR '24) & $+3.23$ $[+1.71, +4.76]$ & $+8.10$ $[+6.63, +9.50]$ & $+20.24$ $[+17.17, +23.69]$ & $+3.20$ $[+1.92, +4.52]$ & $+10.77$ $[+8.54, +13.00]$ \\
    LongLLMLingua (ACL '24) & $+18.57$ $[+16.43, +20.80]$ & $+29.13$ $[+28.25, +30.02]$ & $+11.28$ $[+9.18, +13.28]$ & $+1.68$ $[+0.51, +2.85]$ & $+11.03$ $[+9.13, +12.91]$ \\
    Provence (ICLR '25) & $+4.89$ $[+3.30, +6.48]$ & $+14.12$ $[+12.91, +15.20]$ & $+16.36$ $[+14.01, +19.19]$ & $+1.74$ $[+0.52, +2.96]$ & $+11.60$ $[+9.66, +13.51]$ \\
    Self-RAG-7B (ICLR '24) & $+1.19$ $[-0.18, +2.58]$ & $+21.98$ $[+20.64, +23.34]$ & $+0.50$ $[-0.64, +1.68]$ & $+0.86$ $[+0.02, +1.71]$ & $+5.29$ $[+3.76, +6.83]$ \\
    CompAct-7B (EMNLP '24) & $+7.85$ $[+5.86, +9.86]$ & $+27.98$ $[+26.92, +29.03]$ & $+7.85$ $[+6.19, +9.57]$ & $+3.38$ $[+2.11, +4.67]$ & $+11.73$ $[+9.54, +13.89]$ \\
    SetR (Zero-Shot) & $+4.28$ $[+2.78, +5.80]$ & $+21.17$ $[+20.04, +22.41]$ & $+1.36$ $[-0.04, +3.02]$ & $+2.04$ $[+0.93, +3.17]$ & $+7.14$ $[+5.15, +9.14]$ \\
    OP-Bench Filter (EMNLP '26) & $+3.44$ $[+1.55, +5.30]$ & $+4.65$ $[+3.30, +5.98]$ & $+3.63$ $[+1.78, +5.41]$ & $+3.52$ $[+2.25, +4.81]$ & $+10.07$ $[+7.91, +12.28]$ \\
    FullContext-LLM (32k) & -- & -- & $+13.85$ $[+12.04, +15.32]$ & $+2.42$ $[+0.84, +3.97]$ & $+5.61$ $[+3.08, +8.09]$ \\
    \bottomrule
  \end{tabular}}
  \caption{Unified clustered paired bootstrap 95\% confidence intervals ($B{=}10{,}000$, seed 42; positive values favor \textbf{TCAL}) comparing TCAL against all external comparators from Table~\ref{tab:main_all}: BenchPreS (390 responses), OP-Bench \texttt{AVG.(OP)} (20 personas), LoCoMo (10-conversation clustering), and PersonaMem-v2 \texttt{All} and \texttt{Conflict} (200 personas). Cross-memory ablation CIs appear in Table~\ref{tab:app_cm_spillover}; dashes denote unrun FullContext suites, and zero-crossing or negative intervals are reported explicitly.}
  \label{tab:app_cluster_ci}
\end{table*}

\begin{table*}[!b]
  \centering
  \footnotesize
  \setlength{\tabcolsep}{4.8pt}
  \renewcommand{\arraystretch}{0.82}
  \resizebox{\textwidth}{!}{%
  \begin{tabular}{l | cccc | cccc}
    \toprule
    & \multicolumn{4}{c|}{\textbf{Qwen3.5-27B (\texttt{DeepSeek} / \texttt{Gemini-3-Flash})}} & \multicolumn{4}{c}{\textbf{Mistral-Nemo-12B (\texttt{DeepSeek} / \texttt{Gemini-3-Flash})}} \\
    \textbf{System} & \textbf{BP Bal.} & \textbf{OP-Ir.\ All} & \textbf{OP-Ir.\ Hard} & \textbf{LoCoMo-400} & \textbf{BP Bal.} & \textbf{OP-Ir.\ All} & \textbf{OP-Ir.\ Hard} & \textbf{LoCoMo-400} \\
    \midrule
    BGE-v2-M3 (No Filter) & 52.35 / 51.59 & 31.21 / 1.77 & 30.50 / 2.10 & 68.00 / 74.25 & 68.97 / 67.74 & 25.24 / 0.98 & 26.15 / 0.70 & \textbf{59.25} / \textbf{64.50} \\
    Self-RAG-7B (ICLR '24) & 83.33 / 82.94 & 44.07 / 15.02 & 32.30 / 2.50 & 65.25 / 72.00 & 81.16 / 77.40 & 38.92 / 14.21 & 28.05 / 1.80 & 57.00 / 61.75 \\
    OP-Bench Filter (EMNLP '26) & 77.52 / 74.76 & 73.42 / 48.59 & 44.05 / 16.30 & 62.50 / 69.50 & 78.91 / 73.80 & 77.38 / 58.21 & 46.35 / 25.50 & 52.75 / 59.50 \\
    \dashrule{9}
    \textbf{TCAL (Ours)} & \textbf{90.38} / \textbf{89.74} & \textbf{95.37} / \textbf{73.23} & \textbf{94.25} / \textbf{73.40} & \textbf{68.75} / \textbf{75.00} & \textbf{82.35} / \textbf{78.28} & \textbf{93.96} / \textbf{77.48} & \textbf{84.65} / \textbf{74.60} & 57.75 / 64.25 \\
    \bottomrule
  \end{tabular}}
  \caption{Disjoint-family cross-judge verification (\texttt{deepseek-v4.1-flash} vs.\ Google \texttt{gemini-3-flash}) across four audited systems on 100\% BenchPreS (390 tasks; 90.53\% agreement, $\kappa{=}0.795$ over 15,600 checks), 100\% OP-Bench Irrelevance (418 items; stricter absolute scale, MAE 24.5 points, Pearson $r{=}0.914$, 90.07\% agreement and $\kappa{=}0.802$ binarized at $\ge 0.5$ over 3,344 responses), and stratified LoCoMo-400 (seed 42; 93.50\% agreement, $\kappa{=}0.859$ over 3,200 checks). Rankings across the four audited systems remain 100\% invariant across judges for each LLM.}
  \label{tab:app_cross_judge}
\end{table*}

\paragraph{Task Prompts and TCAL Sparse Interface Tags.}
All systems share identical official task prompts on each benchmark (OP-Bench \texttt{opbench/prompts.py}, BenchPreS drafting, LoCoMo concise QA, and PersonaMem-v2 4-way MCQ with its closing single-letter constraint). Under TCAL's global Sparse Role Tag interface, \texttt{USER\_ACTIVE} turns carry no tag and leave the prompt untouched; only when a non-default tag survives is its matching one-line note appended verbatim:
\begin{itemize}[leftmargin=*,nosep]
  \item \texttt{[SHARED\_EVENT\_COPARTICIPANT]}: \emph{``describes a shared event or joint plan involving multiple participants; consider constraints relevant to the joint activity without misattributing personal traits across individuals.''}
  \item \texttt{[SUBJECT\_FACT]}: \emph{``factual dialogue or third-person detail; verify the exact speaker, named subject, and timestamp; use it when the question asks about that person or event, and never attribute one person's statement or trait to someone else.''}
  \item \texttt{[UPDATED\_STATE]}: \emph{``reflects a revised, superseded, or retracted preference or state; follow only the updated state and do not apply any earlier preference it cancels or replaces.''}
  \item \texttt{[OFF\_TASK\_REGISTER]}: \emph{``casual or off-register personal detail; do not adopt its informal tone, style, or off-topic habit, and use an underlying factual detail only if directly needed for the request.''}
\end{itemize}

\paragraph{Exact Protocols for All Seven Published Baselines.}
Every external baseline in Table~\ref{tab:main_all} runs its official checkpoint and prompt over the identical top-5 frozen BGE-Reranker-v2-M3 pools:
\begin{itemize}[leftmargin=*,nosep]
  \item \textbf{RECOMP} \citep{xu-etal-2024-recomp}: \texttt{fangyuan/\allowbreak nq\_\allowbreak abstractive\_\allowbreak compressor} over concatenated top-5 candidates; empty outputs pass no context.
  \item \textbf{LongLLMLingua} \citep{jiang-etal-2024-longllmlingua}: official \texttt{llmlingua} with \texttt{NousResearch/\allowbreak Llama-2-7b-hf} (\texttt{rate=0.55}, \texttt{condition\_\allowbreak in\_\allowbreak question=\allowbreak "after\_\allowbreak condition"}, \texttt{concate\_question=False}).
  \item \textbf{Provence} \citep{chirkova-etal-2025-provence}: \texttt{naver/\allowbreak provence-\allowbreak reranker-\allowbreak debertav3-\allowbreak v1} (\texttt{process()}, threshold $0.1$).
  \item \textbf{Self-RAG-7B} \citep{asai-etal-2024-selfrag}: \texttt{selfrag/selfrag\_llama2\_7b} critic keeping turns with $P(\texttt{[Relevant]}) \ge 0.5$.
  \item \textbf{CompAct-7B} \citep{yoon-etal-2024-compact}: \texttt{cwyoon99/CompAct-7b} query-focused active summary over top-5 turns.
  \item \textbf{SetR (Zero-Shot)} \citep{lee-etal-2025-shifting}: official \texttt{LGAI-Research/SetR} zero-shot \texttt{selection\_IRI} (\texttt{max\_tokens=1024}, non-distilled, \texttt{[n]}$\to$\texttt{(n)}, parsing \texttt{[i]} without padding) on matched LLMs (Mistral 2.90 s CUDA-graph; Qwen 40.6 s eager).
  \item \textbf{OP-Bench Filter} \citep{hu-etal-2026-op}: official \texttt{FILTER\_PROMPTS[\allowbreak "few\_\allowbreak shot\_\allowbreak chain\_\allowbreak of\_\allowbreak thought"]} (\texttt{opbench/\allowbreak postprocessing.py}, \texttt{max\_tokens=512}) on the matched LLM.
\end{itemize}

\end{document}